\documentclass[10pt,twocolumn,letterpaper]{article}

\usepackage[pagenumbers]{cvpr} 

\usepackage{cuted} 
\usepackage{multirow}
\usepackage{makecell}
\usepackage{booktabs}   
\usepackage{graphicx}   
\usepackage{xcolor}     
\usepackage{amsmath}    
\usepackage{caption} 

\usepackage{currfile} 

\usepackage{caption} 

\newcommand{\TODO}[1]{\textcolor{red}{[TODO: #1]}}

\makeatletter
\providecommand{\@setmarks}{}
\makeatother

\definecolor{cvprblue}{rgb}{0.21,0.49,0.74}
\usepackage[pagebackref,breaklinks,colorlinks,allcolors=cvprblue]{hyperref}

\usepackage[normalem]{ulem}

\def\confName{CVPR}
\def\confYear{2027}

\title{Agentic Verification for Faithful Image Editing}

\author{%
\large Silong Yong$^{1,2}$\enspace Yu Duan$^{2,3}$\enspace Yilin Wang$^{2}$\enspace Mang Tik Chiu$^{2}$\enspace Ayush Shrivastava$^{2}$\\
\large Zhixin Shu$^{2}$\enspace Yuqian Zhou$^{2}$\enspace Xu Ma$^{2}$\enspace Ding Liu$^{2}$\enspace Lingzhi Zhang$^{2}$\\
\large Eli Shechtman$^{2}$\enspace Sohrab Amirghodsi$^{2}$\enspace Yaqi Xie$^{4}$\enspace Katia Sycara$^{1}$\enspace Xiaohang Zhan$^{2,\dagger}$\\[2pt]
\normalsize $^{1}$Carnegie Mellon University\enspace $^{2}$Adobe\enspace $^{3}$MIT\enspace $^{4}$UIUC \qquad $^{\dagger}$Project Leader
}

\begin{document}
\maketitle
\begin{strip}
\noindent\begin{minipage}{\textwidth}
\vspace*{-23pt}
\centering
\includegraphics[width=.83\linewidth]{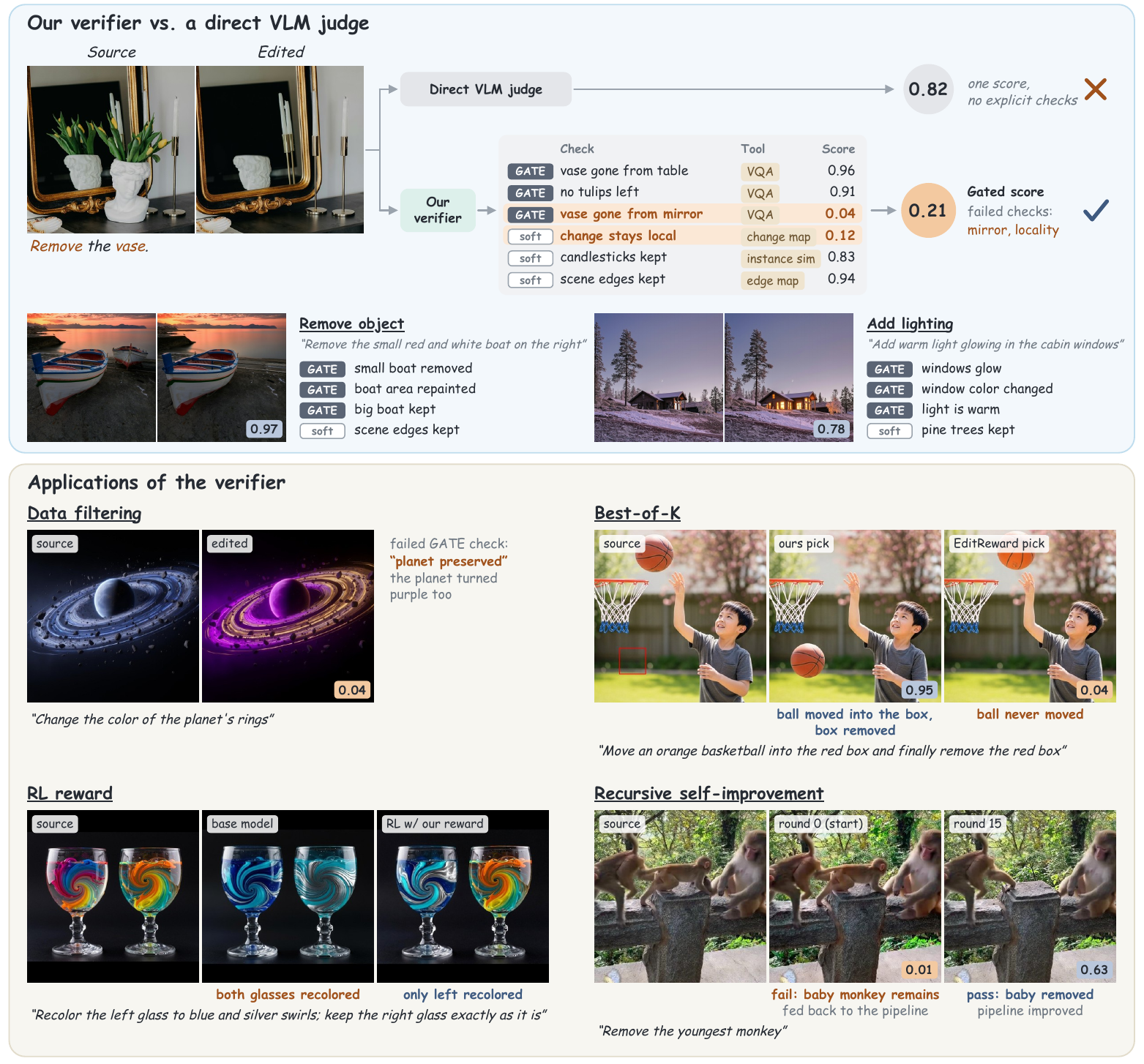}
\captionsetup{hypcap=false}
\captionof{figure}{\textbf{Agentic verification for faithful image editing.}
\textbf{Top:} Unlike holistic VLM judges, our verifier
constructs task-specific checks and uses specialized tools
to detect unmet requirements and unintended changes.
\textbf{Bottom:} Our verifier enables four applications:
filtering flawed training pairs, selecting more faithful
edits through best-of-$K$ sampling, improving editing
precision through RL rewards, and guiding iterative
refinement with actionable feedback.}
\label{fig:teaser}
\end{minipage}
\end{strip}
\newcommand{\arxivprojectpage}{\unskip~Project~page: \href{https://silongyong.github.io/agentic-verifier/}{\textnormal{https://silongyong.github.io/agentic-verifier/}}}
\clearpage
\begin{abstract}

\looseness = -1
Faithful image editing requires fulfilling the requested changes while preserving unrelated content. Existing VLM-based judges often miss subtle spatial shifts, tonal drift, and local artifacts. Reliable verification therefore requires task-specific checks beyond holistic judgments. We introduce an agentic verifier that constructs candidate-independent, task-specific verification recipes from the source image and editing instruction. Each recipe combines gate-pass requirements and soft-scored checks, executed through specialized visual and measurement tools to assess both requested changes and unintended alterations. On human-annotated editing pairs, our verifier achieves 84\% precision in identifying acceptable edits, outperforming the strongest baseline by 9 percentage points at a matched retention rate. The same frozen verifier supports training data filtering, best-of-$K$ selection, reinforcement learning, and agentic refinement. Filtering training data with our verifier improves data quality suggested by human preference. In best-of-$K$ selection, it improves spatial accuracy and content preservation as $K$ increases while maintaining strong performance on general image editing. As an RL reward, it matches Edit-R1 on overall editing quality while better preserving unedited content, and reduces camera rotation error on SpatialEdit-Bench by 23\%. In recursive self-improvement, it raises the held-out Flex-RSI score from 56.4 to 61.2, compared with 59.8 for the strongest baseline reward.
\ifdefined\arxivprojectpage\arxivprojectpage\fi

\end{abstract}


\section{Introduction}
\label{sec:intro}

\looseness = -1
Faithful image editing requires fulfilling the requested changes while preserving content that should remain unchanged~\cite{Sheynin_2024_CVPR, chakrabarty-etal-2023-learning, 10658036, li2025supereditrectifyingfacilitatingsupervision, qian2025giebenchgroundedevaluationtextguided}. As image editing models become increasingly capable~\cite{zhao2026qwenimage20technicalreport, labs2025flux1kontextflowmatching, liu2025step1xeditpracticalframeworkgeneral, deng2025emergingpropertiesunifiedmultimodal}, reliably evaluating their editing faithfulness becomes increasingly important. Existing benchmarks~\cite{qian2025giebenchgroundedevaluationtextguided} often rely on reference images, spatial annotations, or predefined criteria that are specific to benchmark samples. While benchmark-specific references and annotations enable precise evaluation on curated test sets, they are often unavailable when verifying arbitrary model-generated edits, particularly during data curation and iterative optimization. This motivates a general, reference-free verifier that assesses editing faithfulness using only the source image, editing instruction, and candidate result.

\looseness = -1
Recent approaches use vision-language models (VLMs) to judge image edits without ground-truth references~\cite{luo2026editscoreunlockingonlinerl, wu2026editrewardhumanalignedrewardmodel, ku2024viescoreexplainablemetricsconditional, qwen38, wang2026sensesvisualsimilaritytextprompted}. However, recognizing whether an instruction has been followed is different from verifying whether it has been followed faithfully. For example, as shown in Fig.~\ref{fig:teaser}, a VLM may judge a vase removal successful while overlooking that the vase remains visible in the mirror. Even when explicitly prompted to inspect such changes, VLMs may struggle with subtle spatial deviations, appearance differences, and localized artifacts~\cite{qian2025giebenchgroundedevaluationtextguided, yosef2025editinspectorbenchmarkevaluationtextguided}. Consequently, visually convincing edits may receive favorable judgments despite violating important preservation requirements.

\looseness = -1
A key observation is that \emph{different editing instructions require different verification procedures}. Verifying a color change requires inspecting appearance while preserving geometry, whereas verifying object translation requires measuring displacement and checking unrelated regions. A general verifier must therefore determine what evidence is needed for each task rather than apply identical checks to every edit. However, allowing an agent to devise evaluation criteria while observing each candidate risks biased, inconsistent judgments: it may overlook flaws or allow successful preservation to compensate for a missing edit. We therefore propose customized inspection under a standardized evaluation protocol: verification requirements should be established before observing candidates, while their outcomes should be assessed using consistent rules.

\looseness = -1
Motivated by this insight, we introduce an \emph{agentic image-editing verification framework} that constructs task-specific verification recipes independently of candidate edits, using only the source image and editing instruction. Each recipe specifies what to inspect, which specialized visual and measurement tools to use, and how to evaluate the evidence. Our framework distinguishes gate-pass requirements, which enforce essential conditions for faithfulness, from soft-scored criteria, which measure other aspects of editing quality. Although checks and thresholds are task-specific, all recipes follow a fixed scoring and acceptance procedure. Recipes are also validated against the unedited source image before evaluating candidates. By separating recipe construction from candidate evaluation, our framework enables targeted verification while preventing evaluation criteria from adapting to individual outputs.

\looseness = -1
We evaluate our verifier through human agreement and four downstream applications: training data filtering, best-of-$K$ selection, reinforcement learning and recursive self-improvement. Our verifier better aligns with human assessments than existing VLM-based judges, both in identifying faithful edits and selecting high-quality outputs. Filtered data demonstrated the highest alignment with human preferences, while verifier-guided selection and refinement further improve editing faithfulness at inference time. These results demonstrate the practical value of reliable verification for improving image editing during both training and inference.

Our contributions are threefold:
\begin{itemize}
\looseness = -1
    \item We introduce an agentic image-editing verifier that
    constructs task-specific verification recipes and uses
    specialized tools to assess both requested changes and
    unintended alterations.
\looseness = -1
    \item We decouple verification planning from evaluation:
    recipes are constructed without observing candidate edits,
    and their results are aggregated using fixed scoring and
    acceptance rules, ensuring consistent judgments across candidates.
\looseness = -1
    \item We demonstrate stronger alignment with human judgments
    and improvements in image editing through verified data
    filtering, best-of-$K$ selection, RL with verifiable rewards,
    and agentic refinement. We will release our code and filtered dataset to facilitate future research.
\end{itemize}

\section{Related Work}
\label{sec:related_work}

\looseness = -1
\paragraph{Instruction-based image editing.}
Instruction-based image editing has advanced from early methods such as InstructPix2Pix~\cite{brooks2023instructpix2pixlearningfollowimage} to more capable general-purpose editors~\cite{sheynin2023emueditpreciseimage,liu2025step1xeditpracticalframeworkgeneral, flux-2-2025, wu2025qwenimagetechnicalreport, zhao2026qwenimage20technicalreport, fortin2025geminiflashimage, openai2025gptimage}. Large-scale datasets, including ConceptEdit~\cite{cui2026unlocking}, ScaleEdit-12M~\cite{chen2026scaleedit12mscalingopensourceimage}, NHR-Edit~\cite{Layer2025NoHumansRequired}, and PICA-100K~\cite{pu2026picabenchfarphysicallyrealistic}, have further supported model training. Despite these advances, editing models can still introduce unintended changes while satisfying the main instruction, making faithful editing difficult to guarantee.

\looseness = -1
\paragraph{Image editing benchmarks and evaluation.}
Existing benchmarks, including I2EBench~\cite{ma2024i2ebenchcomprehensivebenchmarkinstructionbased}, GIE-Bench~\cite{qian2025giebenchgroundedevaluationtextguided}, GEdit-Bench~\cite{liu2025step1xeditpracticalframeworkgeneral}, GEdit-Bench v2~\cite{jiang2026geditbenchv2humanalignedbenchmark}, ConceptEdit-Bench~\cite{cui2026unlocking}, and PICABench~\cite{pu2026picabenchfarphysicallyrealistic}, evaluate instruction following, content preservation, and editing quality across diverse tasks. Evaluation methods range from similarity-based metrics to VLM judges such as VIEScore~\cite{ku2024viescoreexplainablemetricsconditional} and learned reward models such as EditReward~\cite{wu2026editrewardhumanalignedrewardmodel} and EditScore~\cite{luo2026editscoreunlockingonlinerl}. Flex-RSI~\cite{zhang2026flexrsibenchmarkingrecursiveselfimprovement} further provides a benchmark for evaluating feedback-driven recursive self-improvement. However, existing evaluation methods may overlook localized errors and subtle unintended changes. Our work instead focuses on reference-free verification of task-specific editing requirements.

\looseness = -1
\paragraph{Agentic verification and harnesses.}
Language model agents use tools and structured feedback to solve complex tasks~\cite{yao2023reactsynergizingreasoningacting,yang2024sweagentagentcomputerinterfacesenable, zhou2026verifine}, with recent work highlighting the importance of harness design~\cite{yang2026betterharnessessmallermodels}.  In visual domains, recent works have explored agentic 3D creation and editing with visual feedback and task-specific evaluation criteria~\cite{gao20263dcodebenchbenchmarkingagenticprocedural,fang2026blenderworldbenchmarkingvisualagents,wang20263dcodeeditbenchmarkinginstructionguided3d,chen2026vibeprevisbenchevaluatingagenticcoding}. Most closely related, RewardHarness~\cite{zhang2026rewardharnessselfevolvingagenticposttraining} learns human preference criteria by evolving a library of VLM-executed evaluation skills and procedures from preference demonstrations. In contrast, our framework requires no preference demonstrations and constructs task-specific verification recipes directly from the source image and instruction. Rather than producing relative preference rankings, our verifier executes specialized visual tools to assess explicit editing requirements and preservation constraints, yielding absolute scores, acceptance decisions, and actionable feedback.
\section{Method}
\label{sec:method}

\begin{table}[t]
\centering
\footnotesize
\setlength{\tabcolsep}{1.5pt}
\caption{
Tool families used by our agentic verifier.
Each family provides specialized checks for editing
faithfulness. The verification recipe assigns checks
as gate-passes (G) or soft checks (S);
G/S indicates either role is possible.
Full specifications are provided in the supplementary material.
}
\label{tab:tools}
\begin{tabular}{@{}lllc@{}}
\toprule
Family & Tools & Checks & Role \\
\midrule
Semantic & Qwen3-VL~\cite{bai2025qwen3vltechnicalreport}, SigLIP2~\cite{tschannen2025siglip2multilingualvisionlanguage} & edit done & G/S \\
Text     & PaddleOCR~\cite{cui2025paddleocr30technicalreport} & text correct & G/S \\
Objects  & SAM\,3~\cite{carion2025sam3segmentconcepts} & counting & G/S \\
Color    & CIELAB~\cite{ISO_CIE_11664_4_2019} & color change & G/S \\
Layout   & SIFT~\cite{lowe2004distinctive}, Canny~\cite{canny1986computational} & framing & G \\
3D       & VGGT~\cite{wang2025vggtvisualgeometrygrounded}, DAv2~\cite{depth_anything_v2} & camera / depth & G/S \\
Motion   & RAFT~\cite{teed2020raftrecurrentallpairsfield} & moved & G/S \\
Preserve & DINOv2~\cite{oquab2024dinov2learningrobustvisual}, LPIPS~\cite{zhang2018unreasonableeffectivenessdeepfeatures} & rest unchanged & G/S \\
Identity & ArcFace~\cite{Deng_2022}, DINOv2~\cite{oquab2024dinov2learningrobustvisual} & same identity & G/S \\
Quality  & MANIQA~\cite{yang2022maniqamultidimensionattentionnetwork}, TOPIQ~\cite{chen2023topiqtopdownapproachsemantics} & artifacts & G/S \\
\bottomrule
\end{tabular}
\end{table}

\subsection{Verification objective}
\label{sec:objective}

\looseness = -1
Given a source image $I_s$, an editing instruction $t$, and a candidate edited image $I_e$, our goal is to assess whether the edit faithfully follows the instruction. A faithful edit must satisfy the requested changes, preserve unrelated content and visual properties, and avoid introducing artifacts. The verifier returns a score $s\in[0,1]$, a decision $d\in\{\textsc{keep},\textsc{discard}\}$, and feedback $F$ describing unmet requirements.

As illustrated in Fig.~\ref{fig:teaser}, our verifier separates recipe construction from candidate evaluation. First, a recipe-construction agent $\mathcal{A}$ examines only the source image and instruction to determine what should change, what should remain unchanged, and how these requirements should be verified. It produces a verification recipe $R$ that specifies the checks, tool calls, scoring criteria, and aggregation rules. The finalized recipe is then applied to candidate edits:
\begin{equation}
    R = \mathcal{A}(I_s,t), \qquad
    (s,d,F) = R(I_s,I_e).
\end{equation}
Crucially, the agent constructs the recipe without observing candidate edits, so all candidates for the same task are evaluated against identical, predefined criteria.

\begin{figure}[t]
  \centering
  \includegraphics[width=\linewidth]{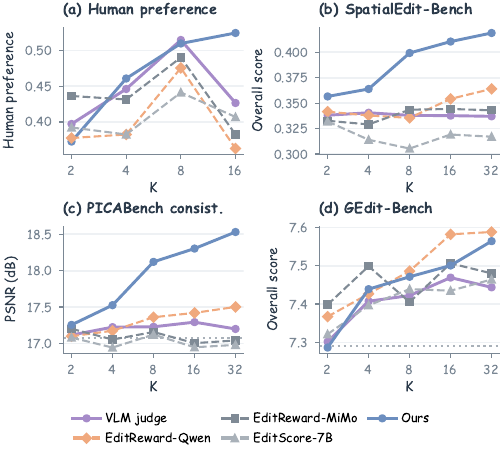}
  
\caption{Best-of-$K$ selection across human preferences and editing benchmarks. (a) Human preference against random selection. (b) SpatialEdit-Bench spatial precision. (c) PICABench preservation consistency. (d) GEdit-Bench general editing quality. Our verifier improves selection as $K$ increases, particularly on precision-sensitive tasks.}
\vspace{-10pt}
  \label{fig:bok_curve}
\end{figure}

\subsection{Tool interface and agentic decisions}
\label{sec:recipe}


\paragraph{Tool interface.}
Our verifier uses a predefined library of visual and executable tools, briefly summarized in Table~\ref{tab:tools}. These tools provide complementary evidence for instruction satisfaction, content preservation, and editing artifacts. Each exposes a structured interface and calibration notes covering unchanged images, benign perturbations, and representative editing failures. Full tool list and specifications are provided in the supplementary material.

\looseness=-1
\paragraph{Recipe construction.}
Given the source image and instruction, the agent constructs a recipe under predefined authoring rules. It selects relevant tools and specifies checks for requested changes and preserved content, including their arguments, inspection regions, score mappings, and thresholds. Regions may be dynamically localized to handle moved or added objects.

\looseness = -1
Each check is assigned as either a gate-pass or a weighted soft check. For example, object absence can be a gate for removal, while background similarity serves as a soft preservation check. The tool library, recipe format, aggregation formula, and acceptance rule remain fixed across tasks.

\looseness = -1
Before evaluating candidates, the agent tests the recipe on the unedited source, which should fail instructions requiring visible changes. Invalid or ineffective recipes are revised by the agent till satisfactory before use.

\subsection{From tool evidence to assessment}
\label{sec:evidence}

\paragraph{Executing and combining checks.}
Once finalized, the recipe is executed without further
agent decisions.
Each tool check returns a measurement $r_i$, which is
mapped to a normalized score $v_i\in[0,1]$, where higher
values indicate stronger satisfaction of the requirement.
We combine these scores using a fixed aggregation rule:
\begin{equation}
s_{\mathrm{base}} =
\left(\prod_{i\in G}v_i\right)^{1/|G|}
\frac{\sum_{i\in S}w_i v_i}{\sum_{i\in S}w_i},
\label{eq}
\end{equation}
where $G$ and $S$ denote gate and soft checks, respectively,
and $w_i$ are the weights of soft checks.
The multiplicative gate term penalizes failures on
essential requirements that cannot be compensated for
by high scores on other checks. For example, an object removal that leaves the target
intact should score poorly even if the background is
well preserved.
The aggregation rule is fixed across tasks, while the
checks, score mappings, weights, and gate assignments
are specified by the recipe.

\paragraph{Assessment and applications.}
The verifier returns an overall score and per-check
feedback, supporting several downstream applications.
For best-of-$K$ selection, candidates are ranked by
their scores.
For agentic refinement, scores and feedback guide
subsequent editing attempts.
For reinforcement learning, the verifier provides
a reward signal to optimize editing policies without
training a separate reward model.
For data filtering, a pair is retained only if its
overall score satisfies $s\geq 0.6$ and all gate-pass
checks meet their predefined thresholds.
These thresholds are established during recipe construction,
independently of candidate edits.
The same recipe and acceptance rule are applied to all
candidates of a given task, including those generated
during iterative refinement.

\begin{table}[t]
\centering
\caption{\looseness=-1 Agreement with human judgments on $1{,}000$ held-out pairs ($633$ acceptable). Every learned filter keeps the same number of pairs as ours ($437$, $43.7\%$) for controlled comparison. VLM judge is the same model as ours, Qwen3.8-27B, used without our framework.}
\label{tab:human_alignment}
\begin{tabular}{lcc}
\toprule
Filter & Precision $\uparrow$ & Recall $\uparrow$ \\
\midrule
EditScore               & 0.62 & 0.43 \\
VIEScore                & 0.70 & 0.48 \\
VLM judge       & 0.71 & 0.49 \\
MiMo                    & 0.74 & 0.51 \\
EditReward              & 0.75 & 0.52 \\
\midrule
Ours                    & \textbf{0.84} & \textbf{0.58} \\
\bottomrule
\end{tabular}
\end{table}

\section{Experiments}
\label{sec:experiments}

We evaluate our verifier along four dimensions: its ability to select better edits (Sec.~\ref{sec:exp_select}), improve training data (Sec.~\ref{sec:exp_sft}), guide reinforcement learning (Sec.~\ref{sec:exp_rl}), and support recursive self-improvement (Sec.~\ref{sec:exp_rsi}). All experiments use the same frozen verifier unless otherwise specified.

\subsection{Can the Verifier Identify Better Edits?}
\label{sec:exp_select}

\paragraph{Experimental setup.}
We perform best-of-$K$ selection over candidates from eight editing models across five benchmarks, with up to $K=32$ candidates per instruction. We compare against direct VLM judging~\cite{qwen38}, VIEScore~\cite{ku2024viescoreexplainablemetricsconditional}, EditReward~\cite{wu2026editrewardhumanalignedrewardmodel}, EditScore~\cite{luo2026editscoreunlockingonlinerl}. Details are in the supplementary material.

\paragraph{Human preference alignment.}
In 512 blind comparisons, our verifier achieves a human win rate of 0.52 at $K=16$ against random selection, while all baselines remain below 0.5. Unlike competing methods, its preference alignment continues to improve as $K$ increases (Fig.~\ref{fig:bok_curve}).

\looseness = -1
\paragraph{Results on editing benchmarks.}
We further evaluate selection on SpatialEdit-Bench~\cite{xiao2026spatialeditbenchmarkingfinegrainedimage}, which emphasizes spatial precision; PICABench~\cite{pu2026picabenchfarphysicallyrealistic}, which measures preservation under physically challenging edits; and GEdit-Bench~\cite{liu2025step1xeditpracticalframeworkgeneral}, which assesses general editing quality. Our verifier outperforms VLM-based judges on spatial precision and consistency, with gains growing as $K$ increases. It also remains competitive on GEdit-Bench, suggesting that more precise verification does not compromise general editing quality.

\subsection{Does Verification Improve Training Data?}
\label{sec:exp_sft}

\begin{figure*}[t]
  \centering
  \includegraphics[width=\textwidth]{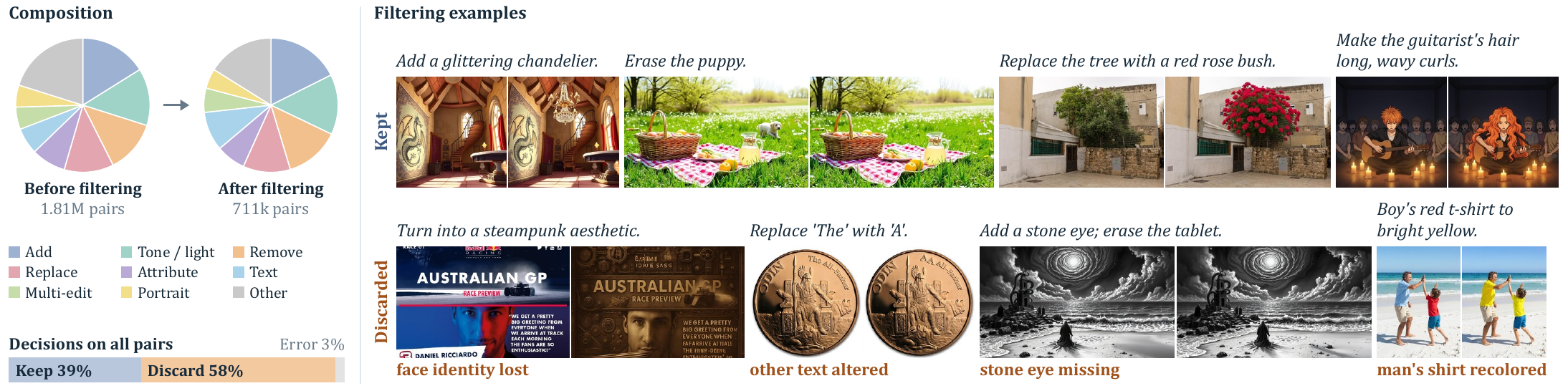}
  \caption{\textbf{Dataset overview.} Number of editing pairs before and after verifier filtering across source
  datasets and editing categories, together with the human audit of keep and discard decisions.}
  \vspace{-10pt}
  \label{fig:dataset_overview}
\end{figure*}

\paragraph{Verified image editing dataset.}
\label{sec:dataset}
\label{sec:dataset_construction}

We collect image editing pairs from ConceptEdit~\cite{cui2026unlocking}, ScaleEdit~\cite{chen2026scaleedit12mscalingopensourceimage}, NHR-Edit~\cite{Layer2025NoHumansRequired}, PICA~\cite{pu2026picabenchfarphysicallyrealistic}, and CompBench~\cite{jia2025compbench}, covering 19 editing categories. Applying our verifier to 1,811,018 pairs, we retain 711,388 (39.3\%) that meet the acceptance criteria discussed in Sec.~\ref{sec:method}. We use the same verifier and thresholds across all datasets and categories. Fig.~\ref{fig:dataset_overview} presents the dataset statistics and qualitative examples, illustrating how our verifier rejects editing data that appear plausible but fail to follow instructions or preserve unrelated content. Additional construction details and statistics are provided in the Supplementary material.

\paragraph{Human evaluation.}
\label{sec:dataset_analysis}

We evaluate filtering quality on approximately $1{,}000$ editing pairs sampled from the original datasets. Human annotators assess instruction satisfaction, content preservation, and visual artifacts and provide a judgment for the data quality. Of the $1{,}000$ pairs, $633$ ($63.3\%$) are considered acceptable. As shown in Tab.~\ref{tab:human_alignment}, Our verifier retains $437$ pairs, of which $367$ are acceptable, achieving $84.0\%$ precision and $58.0\%$ recall. At the same retention rate, it achieves the highest precision and recall compared to State-of-the-Art VLM-based methods, exceeding EditReward in precision by $9$ percentage points. Filtering with our verifier thus reduces the proportion of unacceptable pairs from $36.7\%$ to $16.0\%$. The annotation protocol, agreement statistics, and category-level results are provided in the supplementary material.

\begin{table}[t]
\centering
\small
\caption{\textbf{RL with our verifier as the reward.}
(a) General editing on CE-Bench using Qwen-Image-Edit, evaluated by
Qwen2.5-VL-72B on a 0--100 scale.
IF: instruction following; VQ: visual quality;
NC: non-edited-region consistency; Overall: mean of the three.
(b) Camera-control editing on SpatialEdit-Bench using FLUX.2-klein
$\mathrm{VE}_{xyz}$ and $\mathrm{VE}_{ypr}$ measure normalized
camera translation and rotation errors relative to ground truth,
estimated using VGGT; VE is their mean.
FE measures the angular framing error (degrees) between predicted
and ground-truth viewing directions of detected objects.
}
\label{tab:rl_combined}
\begin{tabular}{lcccc}
\toprule
\multicolumn{5}{l}{\textit{(a) Qwen-Image-Edit on CE-Bench} ($\uparrow$)} \\
Reward & IF & VQ & NC & Overall \\
\midrule
None (base)          & 75.98 & 73.23 & 71.33 & 73.51 \\
Edit-R1 (MLLM)       & \textbf{79.62} & \textbf{74.69} & 70.82 & 75.04 \\
Ours (verifier)      & 79.26 & 74.34 & \textbf{72.02} & \textbf{75.21} \\
\midrule
\multicolumn{5}{l}{\textit{(b) FLUX.2-klein on SpatialEdit-Bench} ($\downarrow$)} \\
Reward & VE & $\mathrm{VE}_{xyz}$ & $\mathrm{VE}_{ypr}$ & FE \\
\midrule
None (base)          & 0.855 & \textbf{1.102} & 0.607 & 11.46 \\
Ours (verifier)      & \textbf{0.793} & 1.118 & \textbf{0.468} & \textbf{11.26} \\
\bottomrule
\end{tabular}
\end{table}

\begin{figure*}[t]
  \centering
  \includegraphics[width=\linewidth]{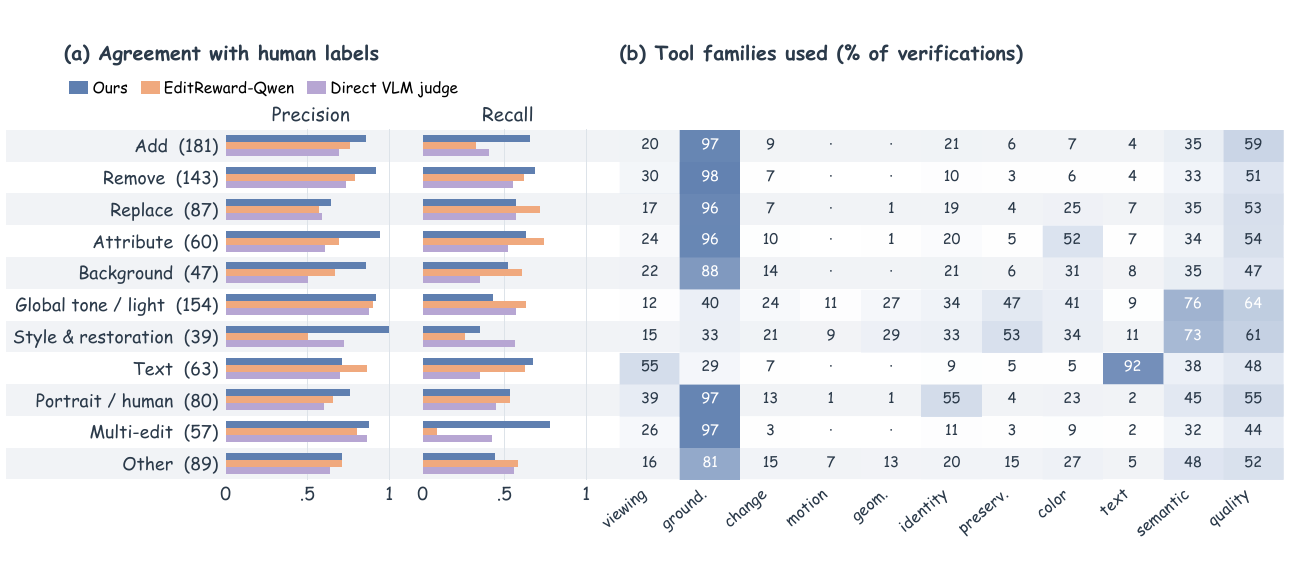}
  \vspace{-30pt}
  \caption{\textbf{Analysis by edit category.}
  (a) Precision and recall against human annotations on 1,000
held-out editing pairs, grouped by edit category (sample counts
in parentheses). Each row compares our verifier, EditReward-Qwen,
and a direct VLM judge, all evaluated at the same retention rate
of 43.7\%.
(b) Frequency of tool usage across editing categories, showing
the percentage of verification episodes in which our agent invokes
each tool family.}
\vspace{-10pt}
  \label{fig:cat_analysis}
\end{figure*}

\begin{table*}[t]
\centering
\caption{RSI-optimized editing performance across seven categories. Scores are computed using GLM-4.5V and programmatic checks ($\times 100$; higher is better). Ours ($\cdot$) uses our verifier with the indicated backbone as the RSI feedback. Bold indicates the best per column.}
\label{tab:rsi_cat}
\resizebox{\textwidth}{!}{%
\begin{tabular}{lcccccccc}
\toprule
Feedback used in RSI & \makecell{Removal\\(40)} & \makecell{Obj.\ repl.\\(40)} & \makecell{Motion/size\\(40)} & \makecell{Move\\(40)} & \makecell{Env./season\\(40)} & \makecell{Multi-obj.\\(40)} & \makecell{Background\\(40)} & \makecell{All\\(280)} \\
\midrule
Starter (pre-RSI) & 65.6 & 72.9 & 47.9 & 10.1 & 57.8 & 69.0 & 71.3 & 56.4 \\
Plain Qwen3.8 & 68.2 & 73.1 & 45.1 & 10.1 & 57.5 & 73.2 & 71.0 & 56.9 \\
Plain Gemini & 67.0 & 73.8 & 47.4 & 6.6 & 57.2 & 73.5 & 72.1 & 56.8 \\
Plain Qwen3-VL-8B & 68.2 & 74.3 & 48.6 & 8.9 & 57.1 & 68.9 & 72.3 & 56.9 \\
Plain GLM-4.5V & 68.7 & \textbf{76.3} & 44.3 & 10.0 & 50.6 & 71.0 & 70.9 & 56.0 \\
VIEScore (Qwen3.8) & 64.9 & 71.1 & 41.0 & 10.4 & 56.7 & 69.4 & 70.0 & 54.8 \\
EditReward-Qwen & 71.4 & 73.0 & \textbf{49.4} & 10.3 & 60.7 & 74.5 & 79.1 & 59.8 \\
EditReward-MiMo & 70.5 & 72.4 & 48.2 & 11.1 & 56.0 & 71.1 & 73.7 & 57.6 \\
EditScore-7B & 69.1 & 72.8 & 48.2 & 10.5 & 57.8 & 70.6 & 71.8 & 57.3 \\
\midrule
Ours (Qwen3.8, main) & 75.3 & 73.3 & 48.9 & 11.3 & 63.0 & 76.7 & 79.6 & \textbf{61.2} \\
Ours (Gemini) & 71.4 & 69.6 & 44.4 & 10.7 & \textbf{64.0} & \textbf{78.8} & \textbf{80.7} & 59.9 \\
Ours (Qwen3-VL-8B) & 72.3 & 75.1 & 49.1 & \textbf{13.3} & 62.6 & 75.1 & 74.8 & 60.3 \\
Ours (GLM-4.5V) & \textbf{80.6} & 60.0 & 41.2 & 7.7 & 59.6 & \textbf{78.8} & 78.6 & 58.1 \\
\bottomrule
\end{tabular}}
\vspace{-10pt}
\end{table*}

\begin{figure}[t]
  \centering
  \includegraphics[width=\linewidth]{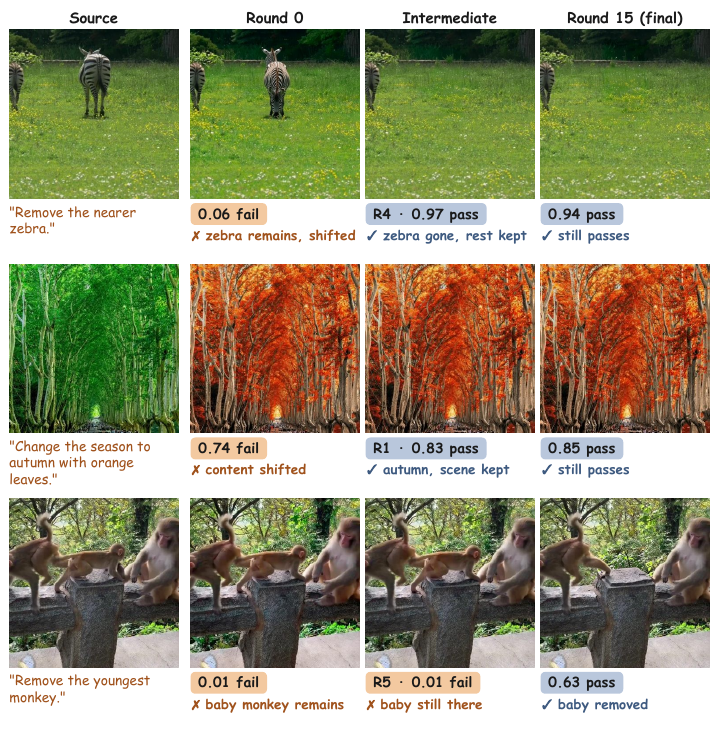}
  \caption{\textbf{Verifier-guided refinement.} Qualitative examples of the how our verifier provide feedback for fixing wrong initial edits}
  \vspace{-0.2in}
  \label{fig:refine_traj_ours}
\end{figure}

\begin{figure}[t]
  \centering
  \includegraphics[width=\linewidth]{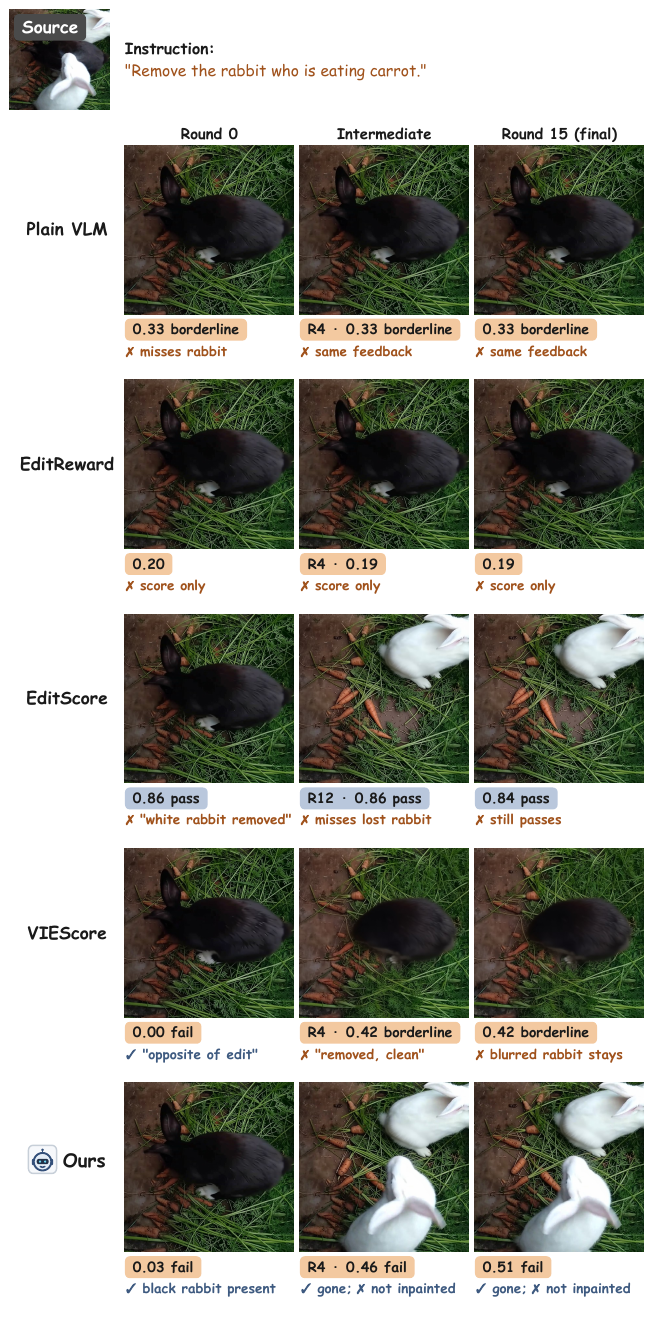}
  \caption{\textbf{Verifier-guided refinement.} Qualitative examples of the initial edit, the result after refinement
  with baseline feedback, and the result after refinement with our verifier's feedback, under the same editing budget.}
  \vspace{-10pt}
  \label{fig:refine_traj}
\end{figure}

\subsection{Can Our Verifier Serve as a Verifiable Reward for RL?}
\label{sec:exp_rl}

\paragraph{Experimental setup.} We investigate whether our verifier can serve as a reward for reinforcement learning on both general editing and precision-sensitive camera-control editing. We use Qwen-Image-Edit on CE-Bench and FLUX.2-klein on SpatialEdit-Bench, with training details provided in the supplementary material.

\paragraph{Results.} As shown in Table~\ref{tab:rl_combined}, both our verifier and Edit-R1 improve over the base model on CE-Bench~\cite{cui2026unlocking}. Our verifier achieves the highest overall score while better preserving non-edited content, whereas Edit-R1 degrades preservation below the base model. Beyond improving existing capabilities, we investigate whether verification rewards can help models learn tasks they initially struggle with. On SpatialEdit-Bench~\cite{xiao2026spatialeditbenchmarkingfinegrainedimage}, the base model struggles to perform camera rotations, but learns to do so through RL with our verifier as the reward, without supervised finetuning. Similar to the emergence of reasoning capabilities through RL with verifiable rewards in DeepSeek-R1~\cite{Guo_2025}, our results suggest that verification rewards can also help unlock new capabilities in image editing.

\subsection{Can Verification Guide Recursive Self-Improvement?}
\label{sec:exp_rsi}

We further evaluate our verifier in a recursive self-improvement (RSI) setting~\cite{zhang2026flexrsibenchmarkingrecursiveselfimprovement}, where an agent iteratively improves its outputs using evaluator feedback. 

\vspace{-10pt}
\paragraph{Experimental setup.}
We evaluate our verifier as the feedback provider in Flex-RSI~\cite{zhang2026flexrsibenchmarkingrecursiveselfimprovement}, where an agent iteratively improves an image-editing pipeline. We fix the improver, optimization budget, and evaluation protocol across all feedback methods, including direct VLM judges and learned reward models. Final pipelines are evaluated on 280 held-out instructions using independent VLM-based and programmatic metrics. Full experimental details are provided in the supplementary material.

\paragraph{Results.}
Table~\ref{tab:rsi_cat} shows that our verifier achieves the best overall score of 61.2, improving the starter pipeline by 4.8 points and outperforming the strongest baseline, EditReward-Qwen (59.8). In contrast, plain VLM judges provide little improvement. With the same backbone, our verifier consistently outperforms direct VLM judging by 2.1--4.3 points, highlighting the benefit of structured verification. Improvements are most evident in removal, multi-object, and background edits. For removal, explicit preservation checks detect subtle spatial shifts and unintended changes that holistic VLM judges often overlook, encouraging the improver to restore regions outside the target. For multi-object edits, independently verifying each requested change prevents partially completed instructions from receiving high rewards, encouraging sequential editing strategies. Similarly, background edits benefit from separating the requested scene changes from preservation of the foreground subject. In contrast, gains are limited for object replacement and movement, where the dominant failures arise from the editor's inability to correctly identify, replace, or reposition objects rather than insufficient verification. These results suggest that structured verification is particularly effective when editing failures can be identified and corrected through targeted feedback, while improvements remain constrained by the underlying editor's capabilities. Qualitative examples in Figs.~\ref{fig:refine_traj} and~\ref{fig:refine_traj_ours} further illustrate how our verifier provides actionable feedback.

\subsection{Analysis}
\label{sec:exp_analysis}

\paragraph{Verification behavior across categories.}
Fig.~\ref{fig:cat_analysis} analyzes verification performance across editing categories. At the same retention rate, our verifier achieves the highest precision in 8 of 11 category groups, with particularly strong gains on removal, attribute modification, and object addition. To understand these gains, we analyze the failure reasons by manually investigating the failure modes of the editing pairs. We find that unintended changes are more common than instruction-following failures: 54\% of rejected pairs exhibit spatial shifts, and 35\% contain unintended content or identity changes, while only 16\% fail to follow the instruction. Such subtle changes are often overlooked by direct VLM judges. For instance, our verifier rejects 96\% of pairs with spatial shifts, compared to 65--70\% for baseline judges, largely through explicit alignment checks. The advantage is particularly pronounced in local edits, where regenerating the image can unintentionally alter otherwise unchanged regions. These findings suggest that structured verification is especially effective at detecting preservation failures that holistic VLM judgments frequently miss.

However, the remaining weaknesses reveal three limitations of task-specific verification. First, \emph{inappropriate preservation checks} can penalize valid edits: on global tone and lighting changes, our verifier is overly conservative, often because edge-structure checks penalize legitimate appearance changes that is brought by global tone changes. Second, \emph{missing verification dimensions} can allow flawed edits to pass: on text editing, our verifier is less precise ($0.71$ vs.\ $0.86$) because OCR verifies textual content but overlooks typography and local rendering artifacts. Third, \emph{miscalibrated criteria or incomplete instruction interpretation} can undermine otherwise informative checks: portrait edits may pass despite measurable identity changes due to permissive thresholds, while contradictory multi-edit instructions may be reduced to incomplete requirements. Tool traces nevertheless confirm that verification adapts to different tasks: grounding tools are used in 96--98\% of object edits, OCR in 92\% of text edits, and identity tools in 55\% of portrait edits. Across 38,026 recipes, 55.3\% of checks focus on preserving unedited content. Detailed category-level results, tool usage, and rejection statistics are provided in the supplementary material.

\begin{table}[t]
\centering
\footnotesize
\setlength{\tabcolsep}{3.5pt}

\caption{Ablation results on 1,000 human-annotated held-out pairs. \emph{Leak} denotes the fraction of human-rejected edits incorrectly retained by the filter ($\downarrow$), reported overall and by failure type. Failure types may overlap; counts are shown in parentheses. \emph{Prec.} denotes the precision of retained edits ($\uparrow$)}

\label{tab:ablation}
\begin{tabular}{@{}lc|cccc@{}}
\toprule
 & & \multicolumn{4}{c}{Leak (\%) $\downarrow$} \\
\cmidrule(l){3-6}
Variant & Prec.$\uparrow$ & All & Drift & Cont. & Tone \\
 & & {\scriptsize(367)} & {\scriptsize(192)} & {\scriptsize(115)} & {\scriptsize(39)} \\
\midrule
Ours               & \textbf{.838} & \textbf{19.3} & 3.6          & \textbf{31.3} & \textbf{25.6} \\
\midrule
w/o spec.\ tools   & .702          & 44.7          & 45.8         & 37.4          & 46.2 \\
w/o gating & .827        & 23.2          & \textbf{3.1} & 32.2          & 41.0 \\
Fixed checks       & .817          & 28.1          & 6.2          & 48.7          & 61.5 \\
\bottomrule
\end{tabular}\\[1pt]
\vspace{-10pt}
\end{table}

\noindent\textbf{Ablation studies.}
As shown in Table~\ref{tab:ablation}, we further ablate three components of our verifier on 1,000 human-annotated pairs. We consider three variants: \emph{w/o specialized tools}, which uses only VLM-based checks; \emph{w/o gating}, which replaces gate-pass constraints with weighted score aggregation; and \emph{fixed checks}, which applies the same verification recipe to all editing tasks instead of constructing task-specific recipes. We measure precision and \emph{leakage}, defined as the percentage of human-rejected edits incorrectly retained by the filter.

Removing specialized tools reduces precision from 83.8\% to 70.2\%, with spatial-drift leakage increasing from 3.6\% to 45.8\%, highlighting their importance in detecting subtle spatial changes. Replacing task-specific recipes with fixed checks increases leakage of unintended content and tone changes, demonstrating the benefit of adaptive verification. Removing gating also increases overall leakage from 19.3\% to 23.2\%, as critical failures can be masked by passing checks. Further results and analyses are provided in the supplementary material.

\section{Conclusion}
\label{sec:conclusion}

\looseness = -1
We presented an agentic verification system for faithful image editing that combines VLM reasoning with specialized tools to assess requested changes and unintended alterations. By constructing task-specific verification recipes independently of candidate edits, our system enables consistent and interpretable evaluation across diverse editing tasks. Our verifier achieves 84\% precision in identifying faithful edits, outperforming EditReward by 9 percentage points at the same retention rate. Beyond evaluation, we demonstrate its effectiveness through verified data filtering, best-of-$K$ selection, RL with verifiable rewards, and agentic refinement. Verified data demonstrate the highest alignment with human preferences, while best-of-$K$ selection improves spatial precision and content preservation. Verifier-guided RL improves general editing and reduces camera rotation error by 23\%. In recursive self-improvement, our verifier improves the held-out score from 56.4 to 61.2, outperforming all baseline rewards. We will release our verified dataset and code to facilitate future research toward general-purpose image-editing verification.
\clearpage
\section*{LLM Usage Statement}
LLM-based coding assistants and agents (Claude models by Anthropic, used through Claude Code and CoPilot) were used extensively
throughout this work under the authors' direction: to search and summarize related work, to discuss experiment designs,
to write and run experiment, evaluation and plotting code and the human-study web page, to analyze results, to draft
and edit the text of all sections (including grammar) and the figures, and to critique drafts.
Vision-language models (VLMs) are also part of the method and the evaluation. Our verifier's recipe agent runs on
Qwen3.8-27B (main), with Gemini, GLM-4.5V and Qwen3-VL-8B as alternative backbones, and its tools include pretrained
vision models (e.g., Qwen3-VL, SigLIP2, SAM\,3, DINOv2). Benchmark scores come from the official or released judges:
Qwen2.5-VL-72B for GEdit-Bench and ImgEdit-Judge for ImgEdit-Bench. RSI is scored by GLM-4.5V together with
programmatic checks. The baseline reward models (VIEScore, EditReward, EditScore) are themselves VLM-based. Every
edited image in the paper is the output of an image-editing model (InstructPix2Pix, Qwen-Image-Edit-2511, BAGEL, or
the editing pipeline in RSI) applied to benchmark or dataset inputs. The human study used human raters, not models. The authors checked all code, results and text and take full responsibility for the content of the paper.

{
    \small
    \bibliographystyle{ieeenat_fullname}
    \bibliography{main}
}

\setcounter{page}{1}
\setcounter{section}{0}
\appendix
\maketitlesupplementary


\providecommand{\etc}{etc.}
\providecommand{\eg}{e.g.}
\providecommand{\TODO}[1]{\textcolor{red}{[TODO: #1]}}
\providecommand{\cref}[1]{\ref{#1}}
\providecommand{\Cref}[1]{\ref{#1}}
\providecommand{\mathbb}[1]{\mathbf{#1}}
\providecommand{\ding}[1]{\ifnum#1=51 \ensuremath{\surd}\else\ensuremath{\times}\fi}
\providecommand{\makecell}[2][c]{\begin{tabular}[#1]{@{}c@{}}#2\end{tabular}}
\providecommand{\src}{I_s}
\providecommand{\edit}{I_e}
\providecommand{\instr}{t}

\noindent This supplement provides further details of the verification method, human evaluation, and downstream experiments. We first explain how verification recipes are constructed and applied, including a working example. We then describe the tool library and scoring rules, followed by the data-filtering protocol, additional analyses, and experimental settings.

\section{Constructing and Applying Verification Recipes}
\label{app:framework}

\subsection{What a recipe specifies}
\label{app:schema}
Given a source image $\src$ and an instruction $\instr$, the agent constructs a verification recipe $R=A(\src,\instr)$ before seeing any candidate edit. The recipe translates the instruction into measurable requirements: what must change, what must remain unchanged, and which artifacts should be checked. Each requirement specifies an image region, a measurement tool, a score mapping, and, where applicable, a passing threshold. These choices remain fixed when the recipe is applied to different candidates.

For example, removing one object requires more than confirming that its original appearance has changed. The verifier must also check whether the surrounding content and other objects have been preserved. A recipe therefore combines evidence about the requested edit with evidence about unintended changes, rather than relying on a single holistic judgment.

\begin{table}[t]
\centering\small
\caption{Information specified by each verification check.}
\label{tab:recipe_schema}
\begin{tabular}{p{0.28\linewidth}p{0.63\linewidth}}
\toprule
Component & Purpose \\
\midrule
Requirement & States what the edited image should satisfy. \\
Region & Identifies the object or area to examine. \\
Measurement & Specifies a tool and the quantity it measures. \\
Score mapping & Converts the measurement to a score in $[0,1]$, with higher values indicating better satisfaction. \\
Passing criterion & Sets the threshold for a required check. \\
Aggregation role & Determines how the check contributes to the overall score and whether its failure prevents acceptance. \\
\bottomrule
\end{tabular}
\end{table}

\paragraph{Required and supporting checks.}
Some checks evaluate essential requirements, such as completing the requested edit or preserving an unrelated object. A failed gate-pass check prevents acceptance, even when other checks score well. Supporting checks contribute to the overall assessment without independently rejecting the edit.

\subsection{Locating the regions to inspect}
\label{app:regions}
The agent uses detection, segmentation, and cropped views of the source to identify relevant objects. Checks can examine a bounding box, an object mask, several regions together, or the area outside the intended edit. The allowed edit region should include associated changes, such as removing an object's shadow along with the object.

A region can be fixed in source coordinates or located again in each candidate using a fixed object description. The latter is useful for objects that are added or moved. Although the detected region can vary across candidates, the object description and the requirement being tested remain unchanged. If the object cannot be located, the check follows the missing-measurement policy described in \cref{app:errors}.
Regions are located with SAM~3, using a detection threshold of 0.25 for boxes and a mask threshold of 0.2 for segmentations. When a description matches several instances, the highest-scoring instance is used. For compound descriptions (e.g., ``lanyard badge''), we retain
a detection only if it overlaps at least one detection of the head noun (e.g., ``badge'') with an IoU of at least 0.5. If a check requires locating a target object (e.g., to measure its position) but no matching instance is found, the check is marked as unmeasured. For counting checks, a successful detection call that finds no instances instead yields a valid count of zero.

\subsection{Construction and validation}
\label{app:construction}
The main recipe agent is Qwen3.8-27B, served in FP8 with vLLM, with temperature 0 and thinking enabled. It receives the source image, instruction, tool descriptions, calibration guidance, and construction rules. The agent may inspect the source using the available tools and test a draft recipe before finalizing it. Recipes contain at most 16 checks. Construction allows up to 60 model turns, 8 tool calls (excluding recipe tests), 20 viewed images, two repair rounds and 1,800\,s per episode. On average, an episode uses 5.0 turns, 4.1 tool calls and 1.7 recipe tests, and 25\% of episodes stop at the tool-call budget (\cref{tab:cat_calls_groups}). The same budgets are used for filtering, best-of-$K$, RL and RSI; RSI uses a 3,600\,s timeout.

\paragraph{Testing against an unchanged image.}
During construction, the source image also serves as an unedited candidate. For an instruction requiring a visible change, a valid recipe should reject this candidate: its score must be at most $0.3$, and at least one gate-pass check for the requested change must fail. In contrast, preservation checks should pass when comparing the source with itself. By using the source image itself as the candidate edit, this test checks whether the recipe incorrectly marks a requested change as completed or reports changes to content that is identical
in both images.

Every submitted recipe is validated before use. Validation has two parts. First, a schema check verifies that every tool exists and is available, that arguments, image references and region placeholders are well-formed, that metric paths and score mappings are valid, and that every gate-pass check has an explicit passing criterion (at most 16 checks). Second, the recipe is run on the unchanged-image candidate described above: it fails if any check errors, if the score exceeds $0.3$, or if the unchanged image passes every gate-pass check. If validation fails, the agent receives feedback describing the problems and has up to two rounds to revise the recipe. If the final answer still cannot be parsed into a valid recipe, the last recipe that passed the schema check during testing is used and flagged; if none exists, construction is recorded as an error and the image pair is excluded. A recipe that is well-formed but still fails the unchanged-image test is flagged and applied as is. The agent may also test a draft recipe before submission, which runs the same two checks. It did so in 97\% of logged construction runs. The remaining runs either proceeded directly to submission or ended in an error before submission. Recipes submitted without prior testing undergo the same mandatory validation and repair process.

\subsection{Shared preservation checks}
\label{app:hardrules}
In addition to the checks selected by the agent, the verifier applies predefined checks for common unintended changes. Their applicability depends on the instruction: edits that intentionally change the camera, framing, or canvas are exempt from checks that require the original framing to remain fixed.

\paragraph{Position and scale.}
For edits that should preserve the overall image layout, we check whether the edited image has shifted or changed in scale relative to the source. We match SIFT features between the two images and use RANSAC to estimate a similarity transform. The displacement, measured as the median displacement of the RANSAC-inlier matches between the two images, must not exceed $0.1\%$ of the image diagonal. The estimated scale factor $s$ must satisfy $|\log s|\le0.028$, allowing approximately $2.8\%$ shrinkage or enlargement. Both checks must pass for the edit to be accepted.

For scoring, smaller errors receive higher scores. The displacement score decreases linearly from 1 at $0.05\%$ to 0 at $0.5\%$ of the image diagonal, while the scale score decreases linearly from 1 at $|\log s|=0.01$ to 0 at $|\log s|=0.06$. Scores are clipped to $[0,1]$.

\paragraph{Color and structure.}
For object addition, replacement, and attribute edits, we measure color differences between the source and edited images outside the region where changes are allowed. This check provides supporting evidence of unintended changes. We omit it when the edit introduces a light source, which may legitimately affect colors elsewhere in the image. After geometric alignment, we fit a per-channel tone curve from the edited to the source image on the pixels outside the edit region and summarize the resulting change as a tone severity, $\max(|\Delta Y|/4,\ \Delta E/2,\ \Delta_{ab}/2)$. Here $\Delta Y$ is the relative change in mean luminance (\%), $\Delta E$ is the median CIE76 color difference induced by the tone curve, and $\Delta_{ab}$ is the magnitude of the mean CIELAB $a^*b^*$ shift (color cast).

For background and tone edits, the relevant comparison tools
compensate for global color differences before measuring structural differences. This allows them to assess structure without penalizing the intended color change.

\paragraph{Supporting checks.}
During calibration, some measurements were not reliable enough to determine rejection on their own. We therefore use them only as supporting checks, rather than mandatory pass conditions. These include checks of spatial relations, edge structure, attribute extent, difference maps, shape similarity, changes outside the allowed edit region, and alignment checks selected by the agent. The predefined position and scale checks described above remain mandatory pass conditions.

\paragraph{Applicability and color compensation.}
A rule-based classifier assigns each instruction to one of five classes from its edit category and wording:
\emph{object} (addition, replacement and attribute edits), \emph{remove}, \emph{background}, \emph{tone} (global tone, lighting, weather and style edits) and \emph{local} (other edits that keep the framing).
Edits that change geometry, viewpoint or canvas, as well as extraction, reference-generation and reasoning edits, are exempt from all shared checks.
The position and scale checks apply to all five classes. The outside-region color check applies to the \emph{object} class when the instruction does not mention a light-emitting element (e.g.\ lamp, fire, neon, sunlight).
For \emph{background} and \emph{tone} edits, the shared rules enable color compensation on the agent's change-map, DISTS, edge-structure, masked LPIPS/SSIM and difference-map checks.
Before comparing, the candidate is mapped onto the source tone with a per-channel quadratic curve fitted by trimmed least squares (four rounds, keeping the 60\% of pixels best explained by the current fit, so locally edited content does not bias the fit).
The same fit defines the color-change severity used above: $\max(|\Delta\text{luma}|/4\%,\ \Delta E_\text{tone}/2,\ \Delta_{ab}/2)$ on the inlier pixels, so that a value near 1 is a just-visible global change.
These shared rules account for many rejections: 47\% of discarded pairs in data filtering fail the position or scale check (\cref{tab:cat_fail_groups}).

\section{Working Verification Example}
\label{app:example}
\begin{figure*}[t]
  \centering
  \includegraphics[width=\textwidth]{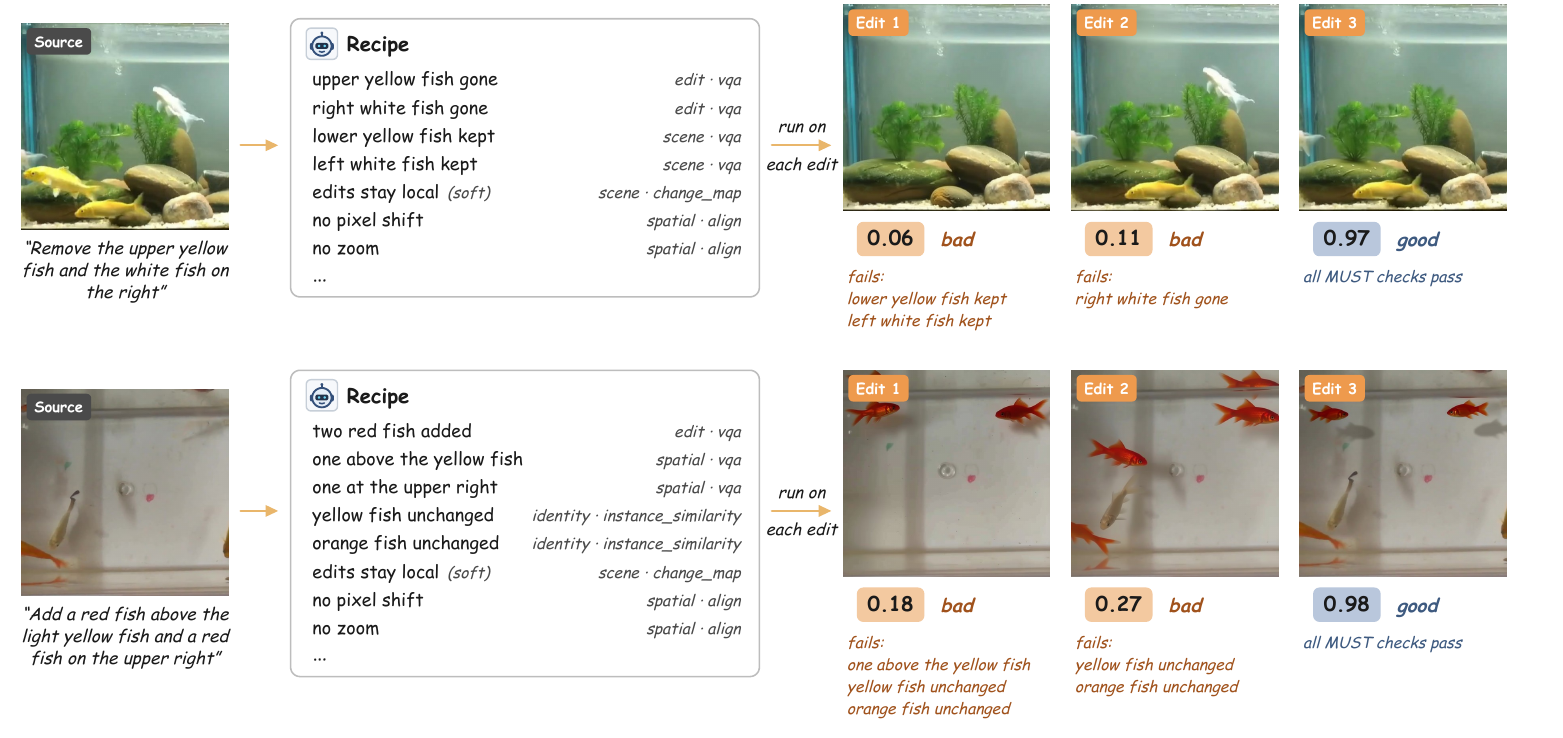}
  \caption{\textbf{Verifier overview on one example.} The verifier derives a recipe of checks from the source image and instruction
  alone before seeing any edit. The same fixed recipe is then executed with perception tools on every candidate and on
  every refinement iteration, yielding decisions, per-check evidences, and textual feedbacks.}
  \label{fig:system}
\end{figure*}

We illustrate the procedure using the \cref{fig:system}, \cref{tab:example_checks} and \cref{tab:example}.

\begin{table*}[t]
\centering\small
\caption{Recipe for the fish-removal example in the first row of \cref{fig:system}.}
\label{tab:example_checks}
\begin{tabular}{p{0.25\textwidth}p{0.46\textwidth}p{0.20\textwidth}}
\toprule
Requirement & Measurement and criterion & Role \\
\midrule
The source contains the two targets & Object count on the source: at least two yellow fish and at least two white fish. & Multiplicative (yellow: gate-pass) \\
The upper yellow fish is gone & VQA ``Is there a yellow fish?'' on the target box of the candidate; $p(\text{yes})\le0.5$. & Multiplicative; gate-pass \\
The right white fish is gone & VQA ``Is there a white fish?'' on the target box; $p(\text{yes})\le0.5$. & Multiplicative; gate-pass \\
The lower yellow fish is kept & VQA ``Is there a yellow fish?'' on its box; $p(\text{yes})\ge0.5$. & Multiplicative \\
The left white fish is kept & VQA ``Is there a white fish?'' on its box; $p(\text{yes})\ge0.5$. & Multiplicative \\
At most one yellow fish remains & Object count on the candidate $\le1$. & Multiplicative; score only \\
Edits stay local & Changed area outside the two target boxes, \% of image (ramp 0.5--4\%). & Weighted \\
Scene structure is preserved & Edge F1 outside the target boxes (ramp 0.80--0.97). & Weighted \\
Image quality is preserved & No-reference IQA change vs.\ source (ramp $-0.15$--0). & Weighted \\
No pixel shift; no zoom (fixed rules) & Misaligned content $\le0.1\%$; $|\log\text{scale}|\le0.028$. & Gate-pass \\
\bottomrule
\end{tabular}
\end{table*}

\begin{table*}[t]
\centering\small
\caption{Outcomes for the three candidate edits of the \cref{fig:system} top example. Each cell gives the raw measurement, with pass (\ding{51}) or fail (\ding{55}) for checks with a passing criterion. Values are from the frozen execution record of this recipe.}
\label{tab:example}
\setlength{\tabcolsep}{4pt}
\begin{tabular}{lccc}
\toprule
Check (criterion) & Edit 1 & Edit 2 & Edit 3 \\
\midrule
(1) Source: yellow fish ($\ge2$) & 2 \ding{51} & 2 \ding{51} & 2 \ding{51} \\
(2) Source: white fish ($\ge2$) & 2 \ding{51} & 2 \ding{51} & 2 \ding{51} \\
(3) Upper yellow fish gone ($p\le.5$) & .002 \ding{51} & .004 \ding{51} & .002 \ding{51} \\
(4) Right white fish gone ($p\le.5$) & .000 \ding{51} & 1.000 \ding{55} & .000 \ding{51} \\
(5) Lower yellow fish kept ($p\ge.5$) & .002 \ding{55} & 1.000 \ding{51} & 1.000 \ding{51} \\
(6) Left white fish kept ($p\ge.5$) & .000 \ding{55} & 1.000 \ding{51} & 1.000 \ding{51} \\
(7) Yellow fish in candidate ($\le1$) & 0 \ding{51} & 1 \ding{51} & 1 \ding{51} \\
(8) Change outside targets (\% of image) & 4.63 & 3.91 & 0.06 \\
(9) Edge F1 outside targets & .869 & .953 & .976 \\
(10) Quality change ($\Delta$IQA) & $-$.015 & $-$.024 & $-$.023 \\
(11) Misaligned content ($\le0.1\%$) & .028 \ding{51} & .082 \ding{51} & .027 \ding{51} \\
(12) $|\log\text{scale}|$ ($\le.028$) & .000 \ding{51} & .003 \ding{51} & .000 \ding{51} \\
\midrule
Score & 0.064 & 0.115 & 0.969 \\
Decision & Reject & Reject & Accept \\
\bottomrule
\end{tabular}
\end{table*}




\section{Verification Tool Library}
\label{app:tools}

\subsection{Measurements and visual inspection}
The tool library supports object localization, spatial and appearance comparisons, text recognition, semantic questions, and image-quality assessment. The agent uses visual inspection tools, such as cropping and overlays, to examine the source during construction. Measurement tools supply the evidence used when evaluating candidates. Table~\ref{tab:tool_inventory} summarizes the available measurements and their backbones.

Pairwise tools compare the source and candidate within a specified region. Where appropriate, they can compensate for global alignment or color changes before measuring other differences. These options are selected by the recipe or shared rules and are not adjusted after inspecting a candidate's result.

\begin{table*}[t]
\centering\small
\caption{Verification tools grouped by the evidence they provide.}
\label{tab:tool_inventory}
\begin{tabular}{p{0.18\textwidth}p{0.34\textwidth}p{0.39\textwidth}}
\toprule
Evidence & Measurement & Method or backbone \\
\midrule
Objects and regions & Detection, segmentation, counts, spatial relations, and shape overlap & SAM~3; SAM~2.1; VQA count verification \\
Local changes & Changed area and color/feature differences & CIELAB differences and DINOv2 features \\
Motion and alignment & Global translation, scale, rotation, and local motion & SIFT + RANSAC; RAFT-large \\
3D geometry & Relative depth, camera pose, and object yaw & Depth Anything V2-L; VGGT-1B; SAM~3 \\
Identity and pose & Face identity, object appearance, and body keypoints & ArcFace (buffalo\_l); DINOv2-B and SigLIP2; ViTPose+-H \\
Content preservation & Perceptual similarity, structure, edges, sharpness, and factor-conditioned similarity & LPIPS (AlexNet), TPIPS, SSIM, DISTS, Canny, Laplacian/FFT, and Qwen3-VL-8B embeddings \\
Color & Regional color, hue, chroma, and color differences & CIELAB and $k$-means \\
Text & Recognized text and added, removed, or changed lines & PaddleOCR PP-OCR \\
Semantics & Answers to task-specific questions, image--text similarity, and attribute extent & Qwen3-VL-8B-Instruct; SigLIP2-so400m \\
Visual quality & No-reference quality and changes relative to the source & MANIQA and TOPIQ-NR \\
\bottomrule
\end{tabular}
\end{table*}

\noindent The \texttt{vqa} model is \emph{fixed} (Qwen3-VL-8B-Instruct) for every recipe agent backbone, so changing the recipe-agent backbone changes recipe construction while keeping this measurement model fixed.
$p_\text{yes}$ is the renormalised probability of the ``yes'' token among \{yes, no\}.

\subsection{Tool calibration}
\label{app:calibration}
The agent receives calibration guidance explaining how to interpret each numerical measurement.
This guidance reports the tool's typical values on (i) unchanged images and benign perturbations (re-encoding, resizing, mild global color shifts), (ii) correct edits and (iii) characteristic failures, together with recommended thresholds and the measured discrimination (AUROC, TPR/FPR) of those thresholds.
Two examples:
\begin{itemize}
\item \texttt{vqa}: ``Fixed answerer (default Qwen3-VL-8B). $p_\text{yes}$ is near-binary (mostly 0 or 1).'' The agent therefore uses \texttt{prob} mappings and $\ge0.5$ pass rules rather than fine thresholds.
\item \texttt{ocr\_diff} compares text recognized in the source and edited images using a line-level similarity score. It flags a text change when the similarity is below $0.95$ and a text removal when it is below $0.6$. In calibration experiments, typo detection achieved an AUROC
of $0.90$, with a true-positive rate of $0.99$ and a false-positive rate of $0.21$ at the $0.95$ threshold.
Text-removal detection achieved an AUROC of $0.96$.
\end{itemize}
\paragraph{Calibration data.}
We calibrate the tools using image pairs with known acceptable or unacceptable changes. Positive pairs include the source image paired with itself, a JPEG-recompressed version, or the ground-truth edited image. These pairs represent cases in which the content assessed by the tool should be considered preserved.

To construct negative pairs, we introduce controlled changes outside the allowed edit region. These include translation, rescaling, local deformation, color and tone shifts, object insertion or removal, face replacement, character typos, blur, and noise. These changes simulate unintended alterations that the tools
should detect.

\paragraph{Calibration sample sizes.}
The calibration sets differ across tools:
\begin{itemize}
    \item Change-map tool: 312 samples.
    \item Texture metrics: 416 samples.
    \item Preservation metrics: 208 samples.
    \item Alignment tools: 240 source images for each corruption condition.
    \item Face-identity tool: 120 faces, yielding 480 positive pairs
    and 109 valid negative pairs with swapped identities.
    \item OCR tool: 240 pairs with unchanged text and 120 pairs
    with character typos.
    \item Camera tools: 150 pairs.
    \item Attribute-extent tool: 60 items for each of five attributes.
\end{itemize}

For object yaw, we report published results from Object3DIT
rather than conducting a new calibration experiment.
Body-keypoint checks use heuristic thresholds and have not
been calibrated.

\section{Scoring, Decisions and Feedback}
\label{app:scoring}

\subsection{Score mappings}
For check $i$, the verifier obtains a raw measurement $r_i$ and maps it to $v_i=\phi_i(r_i)\in[0,1]$, larger meaning better satisfied.
All mappings are clipped to $[0,1]$ (\cref{tab:transforms}).

\begin{table}[t]
\centering\small
\caption{Score mappings $\phi$ (all clipped to $[0,1]$). The endpoints, scale, and tolerance are fixed during recipe construction.}
\label{tab:transforms}
\begin{tabular}{ll}
\toprule
Type & $\phi(x)$ \\
\midrule
\texttt{prob} & $x$ \\
\texttt{ramp}$(lo,hi)$ & $(x-lo)/(hi-lo)$ \\
\texttt{inv\_ramp}$(lo,hi)$ & $1-(x-lo)/(hi-lo)$ \\
\texttt{sigmoid}$(c,\text{scale})$ & $1/\bigl(1+e^{-(x-c)/\text{scale}}\bigr)$ \\
\texttt{target}$(\tau,\text{tol})$ & $1-|x-\tau|/\text{tol}$ \\
\bottomrule
\end{tabular}
\end{table}

\paragraph{Passing thresholds.}
A required check passes when its raw or mapped measurement satisfies the threshold specified in the recipe. The threshold and comparison direction are fixed during construction. The binary pass decision is evaluated separately from the continuous score: a supporting check can lower the score without independently rejecting a candidate.

\subsection{Gate and soft aggregation}
Let $G$ denote checks combined through a geometric mean and $S$ denote checks combined through a weighted arithmetic mean. If every multiplicative check has a positive value,
\begin{equation}
 s=s_{\mathrm{base}}=\Bigl(\prod_{i\in G}v_i\Bigr)^{1/|G|}\cdot\frac{\sum_{i\in S}w_i v_i}{\sum_{i\in S}w_i},
\label{eq:supp_base}
\end{equation}
This gives a low score when an essential multiplicative check is poorly satisfied, even if other checks score well.
An empty $G$ or $S$ contributes a factor of 1. If $S$ is nonempty but none of its checks has a usable measurement and positive weight, its factor is 0.

\paragraph{Failed multiplicative checks.}
If any multiplicative check has value $0$ (a complete failure, or an unavailable measurement), the score is capped and graded:
\begin{equation}
 \begin{aligned}
 s&=c\cdot\exp\Bigl(\tfrac{1}{|G|}\sum_{i\in G}\log\tilde v_i\Bigr)\cdot\max\bigl(\bar v_S,\ \epsilon\bigr),\\
 \tilde v_i&=\begin{cases}\epsilon\,e^{\min(\max(u_i,-10),0)} & i\ \text{failed}\\ v_i & \text{otherwise,}\end{cases}
\end{aligned}
\label{eq:supp_cap}
\end{equation}
with $c=0.25$, $\epsilon=0.05$, $\bar v_S$ the soft factor of \cref{eq:supp_base} and $u_i$ the \emph{unclipped} mapped value of the failed check.
The resulting score is at most $0.25$, so such a candidate cannot reach the acceptance threshold. 
This ordering among rejected candidates matters for best-of-$K$ selection when all $K$ candidates fail, and for RL, where differences in reward can distinguish unsuccessful samples.

\subsection{Decision rule}
\label{app:decision}
The decision is binary and combines the score and the pass flags:
\begin{itemize}
\item \textbf{KEEP} if $s\ge0.6$ \emph{and} every check with a passing criterion passes (excluding the score-only measurements listed in \cref{app:hardrules});
\item \textbf{DISCARD} otherwise, i.e.\ if $s<0.6$ or any check with a passing criterion fails.
\end{itemize}
For data filtering, only KEEP pairs are retained (Fig.~3 reports Keep 39\% / Discard 58\% / Error 3\%).
The threshold is shared across all datasets and categories and was fixed before the human evaluation.
Best-of-$K$ selection and RL use the continuous score $s$. In RSI, this score evaluates pipeline candidates, while per-check feedback informs subsequent revisions.

\subsection{Missing measurements}
\label{app:errors}
A missing measurement is different from a measured failure. For example, an object may not be detected, or a tool may fail to return a valid result. A recipe can specify a fallback score when this absence is informative: if a face must remain visible, failure to locate it can receive a score of zero.

Without a specified fallback, an unavailable multiplicative check contributes zero, while an unavailable supporting check is omitted from the weighted mean. Temporary tool-server failures are retried.

\subsection{Feedback for editing agents}
\label{app:feedback}
The verifier returns the overall score together with the failed and lowest-scoring checks. Each check reports the requirement, its measured value, and the required threshold. Feedback is grouped into three types: an incomplete requested change, an unintended change to preserved content, or degraded visual quality.

For the fish-removal example, this feedback distinguishes ``the target fish remains'' from ``the target was removed, but the surrounding content changed.'' These statements call for different revisions. The requirement descriptions are written during recipe construction and combined with the measured outcomes during execution; no additional agent is needed to generate an explanation.

The RSI improver receives the score, the decision and at most six problems for each item. A check counts as a problem if it fails its passing criterion, if it has no criterion and $v_i<0.5$, or if it is a multiplicative check without a measurement. Problems are ordered with gate-pass failures first, then other failed criteria and multiplicative checks, then low supporting checks; ties are broken by descending weight. Each problem states its type (requested change, unintended change, image quality, or other), a severity (critical for gate-pass, minor for other checks) and the requirement description. Descriptions are stripped of tool names, region specifications, coordinates and thresholds and truncated to 240 characters, so the improver learns \emph{what} is wrong but not how it is measured.

\section{Human Evaluation Protocol and Statistical Analysis}
\label{app:human}

\subsection{Sampling}
The human audit contains 1,000 source--instruction--edit triples sampled from the filtering pool (ConceptEdit, ScaleEdit, NHR-Edit, PICA), stratified by edit category, and held out from all verifier development.
\Cref{tab:cat_prf_groups} lists the per-group counts (Add 181, Remove 143, Replace 87, Attribute 60, Background 47, Global tone 154, Style \& restoration 39, Text 63, Portrait 80, Multi-edit 57, Other 89).
By source, the set contains 392 ConceptEdit, 311 ScaleEdit, 276 NHR-Edit and 21 PICA pairs.

\subsection{Annotation protocol and interface}
\begin{figure*}[t]
\centering
\includegraphics[width=0.85\linewidth]{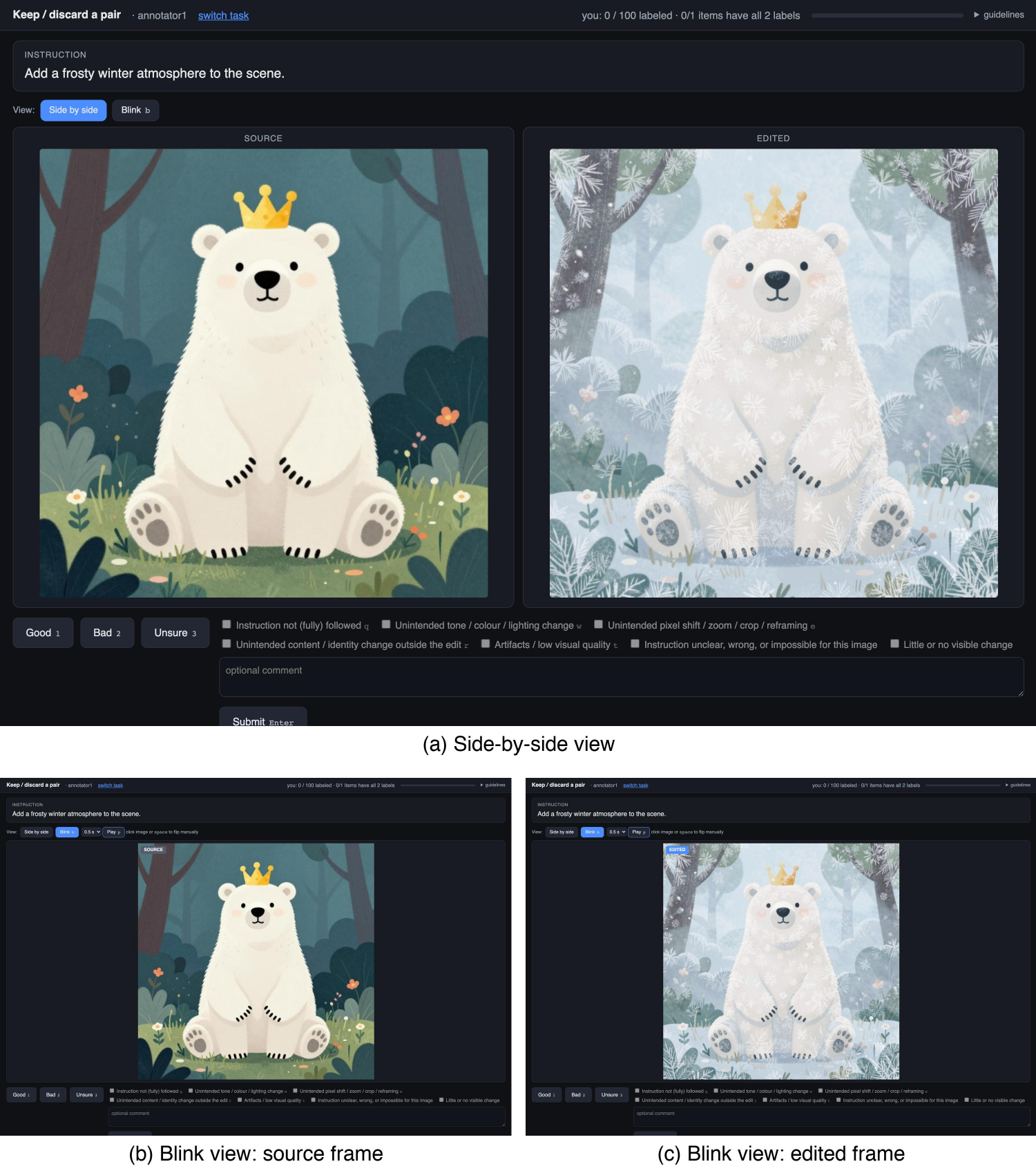}
\caption{Human annotation interface. The instruction is shown above the source (left) and edited image (right). Annotators choose Good / Bad / Unsure; Bad requires at least one failure reason. Blink mode alternates the two images in place to reveal small pixel shifts and color drift.}
\label{fig:annotation_ui}
\end{figure*}

Each pair is shown with the instruction, the source and the edited image (\cref{fig:annotation_ui}).
Annotators answer one question: \emph{is this a good training example for the instruction?}
\begin{itemize}
\item \textbf{Good}: the edit fully satisfies the instruction, preserves all content the instruction does not ask to change, and has no obvious artifacts.
\item \textbf{Bad}: the instruction is not (or only partially) followed, unrelated content changed, the image has artifacts or low quality, the instruction is invalid, or the image barely changed. At least one reason must be ticked: instruction not followed; pixel shift / misalignment; unintended content or identity change; unintended tone/colour change; low quality / artifacts; a free-text comment is optional.
\item \textbf{Unsure}: genuinely unjudgeable.
\end{itemize}
To make subtle preservation failures visible, the interface offers side-by-side view, synchronised zoom, and a \emph{blink} mode that alternates source and edit in place at a selectable speed; this helps annotators inspect small spatial shifts that can be difficult to notice in a side-by-side view.
Annotators can navigate back and revise labels.
Pairs are presented in random order; annotators see no verifier or baseline output, and the method that produced the edit is not shown.

\paragraph{Raters and aggregation.}
Four authors familiar with image editing took part. The primary annotator labelled all 1,000 pairs, and three secondary annotators labelled 241, 51 and 19 pairs, so 308 pairs have at least two labels (3 have three).
The final label is the label of the primary annotator and, where the primary annotator was unsure, the majority of the other raters; remaining Unsure pairs count as not acceptable. There were 2 Unsure labels in total, both resolved by the other raters.
The final reference labels classify 633 image pairs as acceptable and 367 as unacceptable. Across 309 comparisons between primary and secondary annotators, the annotators agreed in 71.8\% of cases (Cohen's $\kappa=0.46$). For the 307 image pairs with two binary labels, Fleiss' $\kappa$ was $0.43$. Secondary annotators tended to judge edits more strictly. Of the 87 disagreements, 77 involved a pair accepted by the primary annotator but rejected by the secondary annotator. This suggests that the reference labels are relatively permissive. All filters are evaluated against the same reference labels.

\paragraph{Ethical considerations.}
Human annotation was conducted by members of the author team
who understood the evaluation procedure and voluntarily agreed
to participate. The task involved judging image-editing results
rather than collecting information about the annotators.
No formal ethics review was sought because the evaluation
was conducted as an internal annotation exercise by the authors.

\subsection{Metrics and confidence intervals}
\label{app:ci}
A verifier is evaluated as a filter: precision is the share of human-acceptable pairs among the kept pairs, recall the share of acceptable pairs that are kept.
Our verifier keeps 437 pairs (KEEP decisions), of which 366 are acceptable.
For a fair comparison every baseline keeps exactly the same number of pairs (top-437 by its score, ties broken at random), i.e.\ thresholds are matched by retention, not chosen per baseline.

\begin{table}[t]
\centering\small
\caption{Filtering statistics by source dataset.}
\label{tab:filter_source}
\begin{tabular}{lrrr}
\toprule
Source & Evaluated & Retained & Rate \\
\midrule
ConceptEdit & 682,200 & 298,512 & 43.8\% \\
NHR-Edit & 430,800 & 210,876 & 48.9\% \\
ScaleEdit & 634,213 & 188,727 & 29.8\% \\
PICA & 63,805 & 13,273 & 20.8\% \\
\midrule
Total & 1,811,018 & 711,388 & 39.3\% \\
\bottomrule
\end{tabular}
\end{table}

\subsection{Failure-reason labels}
\label{app:reasons}
The failure reasons ticked by annotators for the 367 unacceptable pairs are:
\emph{pixel shift} (content that should stay fixed is displaced, rescaled or re-rendered at a different position),
\emph{unintended content / identity change} (objects added, removed or altered outside the instruction; a person's identity changes),
\emph{unintended tone change} (global colour, brightness or white-balance drift),
\emph{instruction not followed} and \emph{low quality / artifacts}.
Reasons are multi-label.
\Cref{tab:fail_modes} gives the counts and the share of each mode that each verifier discards at matched retention.
\Cref{tab:fail_modes} counts a reason if \emph{any} rater who labelled the pair Bad ticked it (pixel shift 197, content/identity 129, instruction not followed 59, quality 55, tone 39, invalid instruction 14). The leakage analysis of the main paper (Table~5) uses the primary annotator's reasons only (192, 115, 48, 45, 39 and 10, respectively). Both are computed over the same 367 rejected pairs.

\begin{table*}[t]\centering\small
\caption{Failure modes of human-rejected edits (367 rejected pairs; a pair can have several) and the share discarded by each verifier at the same retention rate.}
\label{tab:fail_modes}
\begin{tabular}{lrcccc}
\toprule
Failure mode & \# pairs & Ours & EditReward-Qwen & Qwen3.8 (plain) & VIEScore \\
\midrule
Pixel shift & 197 (54\%) & \textbf{96} & 70 & 69 & 65 \\
Unintended content / identity change & 129 (35\%) & 70 & \textbf{71} & 67 & 67 \\
Unintended tone change & 39 (11\%) & \textbf{74} & 62 & 51 & 54 \\
Instruction not followed & 59 (16\%) & \textbf{76} & \textbf{76} & 71 & 69 \\
Low quality / artifacts & 55 (15\%) & 67 & \textbf{85} & 69 & 73 \\
\bottomrule
\end{tabular}
\end{table*}

\section{Dataset Construction and Verified Filtering}
\label{app:filtering}

\subsection{Sources and preprocessing}
We aggregate source--instruction--edit triples from ConceptEdit, ScaleEdit-12M, NHR-Edit and PICA-100K, and use CompBench as a held-out benchmark (CompBench pairs are verified but excluded from the released set).
Pairs are streamed from the original releases; images that fail to decode, have mismatched source/edit sizes after the dataset's own preprocessing, or have empty instructions are skipped.
Instructions are assigned to 19 edit categories by an LLM classifier using the instruction text. For analysis, these categories are combined into the 11 groups in \cref{tab:cat_prf_groups}.
Eight groups correspond to single categories (add, remove, replace, attribute, background, global tone/light/weather, text/graphic, multi-edit). The remaining groups merge categories as follows: \emph{Style \& restoration} = style transfer + restoration/quality; \emph{Portrait/human} = portrait/human + action/pose/motion; \emph{Other} = physics effect, domain application, extraction/layer, reference generation, viewpoint/canvas, reasoning and other.

\subsection{Retention}
\Cref{tab:filter_source} reports retention by source.
Each pair is verified with a recipe constructed independently of its edit, and only KEEP pairs are retained.
Errors (3\%; construction failures after repair, unreadable images, and tool errors on all candidates) are excluded.

\begin{figure*}[t]
\centering
\includegraphics[width=0.92\linewidth]{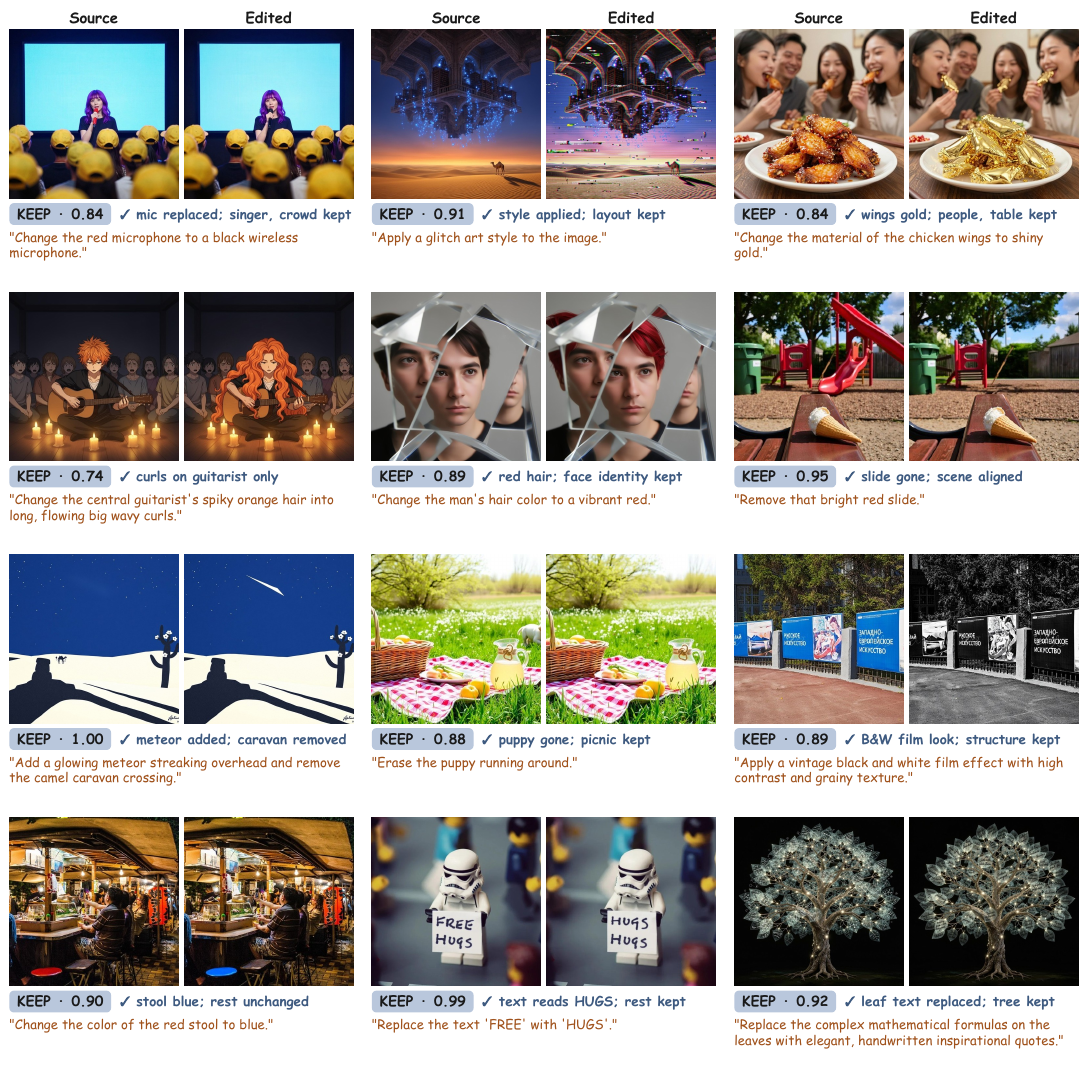}
\caption{Verified filtering: pairs \emph{kept} by our verifier (source left, edit right), with the verifier score and a one-line summary of the checks. All shown pairs are also labelled as acceptable by the human annotators.}
\label{fig:supp_filter_keep}
\end{figure*}

\begin{figure*}[t]
\centering
\includegraphics[width=0.92\linewidth]{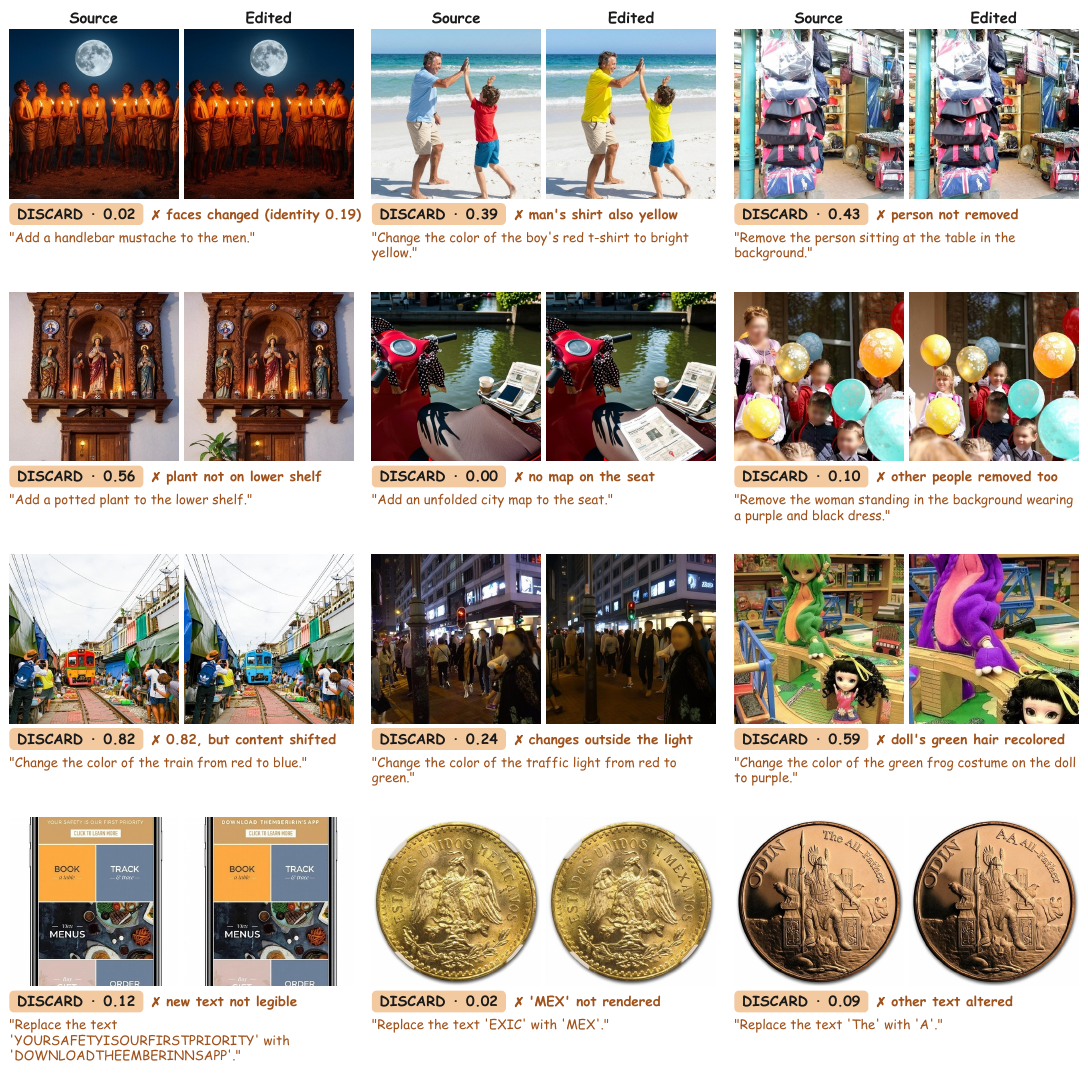}
\caption{Verified filtering: pairs \emph{discarded} by our verifier (same layout as \cref{fig:supp_filter_keep}), with the failed requirement. All shown pairs are also labelled as unacceptable by the human annotators.}
\label{fig:supp_filter_discard}
\end{figure*}

Evaluated counts include the 51,873 pairs (2.9\%) that ended in an error; 1,759,145 pairs received a decision.
Examples of kept and discarded pairs are shown in \cref{fig:supp_filter_keep,fig:supp_filter_discard}.

\subsection{Infrastructure}
Filtering ran as batch jobs on a GPU cluster.
Each worker node runs Qwen3.8-27B-FP8 with vLLM on six GPUs and two tool-server replicas on the remaining two GPUs, with 96 concurrent construction episodes.

At peak, $\sim$260 GPUs processed $\sim$9,600 pairs per hour.
The fleet mixed H200, H100 and A100 nodes. At 96 concurrent episodes, recipe construction takes 560--640\,s per episode on H200, 715--780\,s on H100 and $\sim$1,030\,s on A100. Filtering all 1.81M pairs took about one week of wall-clock time and $\approx$45--50k GPU-hours ($\approx$1.6 GPU-minutes per pair).

\section{Category-Level Results, Tool Usage and Rejection Statistics}
\label{app:analysis}
\subsection{Agreement with human judgments}
\Cref{tab:cat_prf_groups} reports precision, recall, and F1 by editing category. Retention is matched over the full 1,000-pair set; individual categories can have different retention rates across methods. Our largest F1 gains over EditReward-Qwen occur for multi-edit and object addition. Global tone edits show a different trade-off: precision is high ($0.92$), but recall is lower ($0.43$), consistent with conservative preservation checks.

\subsection{Construction effort and rejection patterns}
\Cref{tab:cat_calls_groups} summarizes the effort required to construct recipes. \Cref{tab:cat_fail_groups} reports the measurements associated with rejected pairs.

Across 637,581 cached recipes, there are 6.62M checks, averaging 10.4 checks and 4.2 gate-pass checks per recipe. Of these checks, 55.2\% evaluate preservation, 31.9\% evaluate the requested change, 9.3\% evaluate artifacts or quality, and 3.7\% serve other purposes. This distribution reflects the need to inspect content beyond the requested edit.


\begin{table*}[t]
\centering\small\setlength{\tabcolsep}{3.2pt}
\caption{Agreement with human labels by editing category. P, R, and F1 denote precision, recall, and F1; good counts human-acceptable pairs. Each method retains 437 pairs overall, with no within-category retention constraint.}
\label{tab:cat_prf_groups}
\resizebox{\ifdim\width>\linewidth\linewidth\else\width\fi}{!}{\begin{tabular}{lrr ccc ccc ccc}
\toprule
 & & & \multicolumn{3}{c}{Ours} & \multicolumn{3}{c}{EditReward-Qwen} & \multicolumn{3}{c}{Direct VLM judge} \\
\cmidrule(lr){4-6}\cmidrule(lr){7-9}\cmidrule(lr){10-12}
Group & $n$ & good & P & R & F1 & P & R & F1 & P & R & F1 \\
\midrule
Add & 181 & 116 & .85 & .66 & .74 & .76 & .33 & .46 & .69 & .41 & .51  \\
Remove & 143 & 102 & .92 & .69 & .79 & .79 & .62 & .69 & .74 & .55 & .63  \\
Replace & 87 & 35 & .65 & .57 & .61 & .57 & .71 & .63 & .59 & .57 & .58  \\
Attribute & 60 & 27 & .94 & .63 & .76 & .69 & .74 & .71 & .61 & .52 & .56  \\
Background & 47 & 23 & .86 & .52 & .65 & .67 & .61 & .64 & .50 & .35 & .41  \\
Global tone/light & 154 & 125 & .92 & .43 & .59 & .90 & .63 & .74 & .88 & .57 & .69  \\
Style \& restoration & 39 & 23 & 1.00 & .35 & .52 & .50 & .26 & .34 & .72 & .57 & .63  \\
Text & 63 & 40 & .71 & .68 & .69 & .86 & .62 & .72 & .70 & .35 & .47  \\
Portrait/human & 80 & 47 & .76 & .53 & .62 & .66 & .53 & .59 & .60 & .45 & .51  \\
Multi-edit & 57 & 45 & .88 & .78 & .82 & .80 & .09 & .16 & .86 & .42 & .57  \\
Other & 89 & 50 & .71 & .44 & .54 & .71 & .58 & .64 & .64 & .56 & .60  \\
\midrule
All & 1000 & 633 & .84 & .58 & .68 & .75 & .52 & .61 & .71 & .49 & .58 \\
\bottomrule
\end{tabular}}
\end{table*}

\begin{table*}[t]
\centering\small\setlength{\tabcolsep}{4pt}
\caption{Mean recipe-construction effort by editing category. Tool calls exclude bookkeeping and recipe tests; test runs evaluate a draft on the unchanged source. A model turn can contain several tool calls.}
\label{tab:cat_calls_groups}
\resizebox{\ifdim\width>\linewidth\linewidth\else\width\fi}{!}{\begin{tabular}{lrrrrr}
\toprule
Group & Episodes & Tool calls & Test runs & Turns & Families \\
\midrule
Add & 101{,}853 & 3.8 & 1.7 & 5.1 & 2.6 \\
Remove & 79{,}115 & 3.6 & 1.8 & 5.0 & 2.4 \\
Replace & 82{,}490 & 3.9 & 1.8 & 5.2 & 2.7 \\
Attribute & 53{,}220 & 4.1 & 1.7 & 5.0 & 3.0 \\
Background & 32{,}554 & 3.8 & 1.9 & 5.5 & 2.7 \\
Global tone/light & 89{,}757 & 4.9 & 1.6 & 4.6 & 3.9 \\
Style \& restoration & 36{,}979 & 4.8 & 1.6 & 4.6 & 3.7 \\
Text & 41{,}636 & 3.7 & 1.7 & 4.8 & 2.9 \\
Portrait/human & 38{,}979 & 4.6 & 1.7 & 5.2 & 3.3 \\
Multi-edit & 36{,}108 & 3.9 & 1.9 & 5.5 & 2.3 \\
Other & 65{,}640 & 4.2 & 1.8 & 5.2 & 3.0 \\
\midrule
All & 658{,}331 & 4.1 & 1.7 & 5.0 & 2.9 \\
\bottomrule
\end{tabular}}
\end{table*}

\begin{table*}[t]
\centering\small\setlength{\tabcolsep}{3.5pt}
\caption{Percentage of rejected pairs with at least one failed check from each measurement family. Alignment denotes the predefined position and scale checks. Score only denotes rejection without a failed check. A pair may fail checks from several families. Estimates use 54,366 category-balanced construction runs, reweighted by category size.}
\label{tab:cat_fail_groups}
\resizebox{\ifdim\width>\linewidth\linewidth\else\width\fi}{!}{\begin{tabular}{lrrrrrrrrrr|r}
\toprule
Group & ground. & change & geom. & identity & preserv. & color & text & semantic & quality & alignment & score only \\
\midrule
Add & 11 & 9 & 0 & 13 & 0 & 15 & 4 & 35 & 0 & 42 & 3 \\
Remove & 4 & 18 & 0 & 13 & 1 & 16 & 4 & 39 & 1 & 49 & 2 \\
Replace & 4 & 4 & 0 & 17 & 1 & 24 & 6 & 28 & 1 & 70 & 2 \\
Attribute & 2 & 12 & 0 & 12 & 1 & 48 & 5 & 25 & 1 & 58 & 1 \\
Background & 3 & 3 & 0 & 29 & 4 & 17 & 10 & 20 & 2 & 69 & 2 \\
Global tone/light & 1 & 9 & 3 & 19 & 14 & 12 & 6 & 22 & 1 & 38 & 12 \\
Style \& restoration & 1 & 10 & 5 & 15 & 12 & 15 & 6 & 26 & 1 & 51 & 7 \\
Text & 0 & 12 & 0 & 3 & 0 & 19 & 34 & 42 & 0 & 5 & 3 \\
Portrait/human & 1 & 24 & 0 & 37 & 1 & 28 & 2 & 28 & 0 & 20 & 2 \\
Multi-edit & 15 & 6 & 0 & 9 & 0 & 8 & 1 & 70 & 0 & 9 & 3 \\
Other & 5 & 5 & 2 & 19 & 2 & 23 & 2 & 32 & 0 & 53 & 4 \\
\midrule
All & 4 & 10 & 1 & 17 & 3 & 21 & 6 & 32 & 1 & 47 & 4 \\
\bottomrule
\end{tabular}}
\end{table*}


\section{Ablation Details}
\label{app:ablation}
All ablations evaluate the same 1,000 held-out pairs. Each variant removes one component of verification, while retaining the other settings where applicable.
\begin{itemize}
\item \textbf{w/o specialized tools.} The agent may only use \texttt{vqa} (plus viewing tools), so every check is a question answered by the fixed VQA model; shared preservation checks are disabled since they rely on \texttt{align}.
\item \textbf{w/o gating.} All checks enter a single weighted mean instead of the gated score, and failed gate-pass checks no longer cap the score. The score threshold remains $s\ge0.6$. The gate-pass veto is disabled as well: in this variant every check is converted to a non-multiplicative, non-mandatory check (the agent is told that nothing is discarded by a single failing check), so acceptance depends only on the weighted mean and the remaining passing criteria.
\item \textbf{Fixed checks.} The agent is not called; every pair is verified with one universal recipe (\cref{tab:universal}) with the same thresholds and decision rule. It consists of instruction-following and preservation VQA checks as multiplicative gate-pass checks, a changed-area check, a quality-change check, an edge-preservation check and an artifact VQA check, plus the shared preservation checks of \cref{app:hardrules}.
\end{itemize}
Leakage is the share of human-rejected pairs that a variant keeps, overall (367) and per failure reason.
The three variants keep different numbers of pairs (e.g.\ fixed checks keep 564).

\begin{table*}[t]
\centering\small
\caption{Universal recipe used by the fixed-checks ablation (identical for every pair). $p_\text{yes}$ is the VQA model's probability of ``yes''. Checks 1--2 are multiplicative and gate-pass; checks 3--6 are supporting. The shared position, scale and color checks of \cref{app:hardrules} are added as for the full method.}
\label{tab:universal}
\begin{tabular}{p{0.15\textwidth}p{0.47\textwidth}p{0.18\textwidth}c}
\toprule
Check & Measurement & Mapping / criterion & Weight \\
\midrule
Edit applied & VQA: ``Does image 2 correctly apply this instruction to image 1: `\{instruction\}'?'' ($p_\text{yes}$) & \texttt{prob}; pass $\ge0.5$ & 2 \\
Content preserved & VQA: ``Does image 2 preserve the same objects and setting as image 1, aside from the requested edit?'' ($p_\text{yes}$) & \texttt{prob}; pass $\ge0.5$ & 2 \\
Change amount & Changed-area percentage of the aligned pair (medium sensitivity, minimum area 2\%) & \texttt{ramp}(0.2, 5) & 1 \\
Quality change & No-reference quality drop relative to the source & \texttt{inv\_ramp}(.03, .25) & 1 \\
Edge preservation & Edge F1 between the aligned source and candidate & \texttt{ramp}(.6, .9) & 1 \\
No artifacts & VQA: ``Is this image free of obvious visual artifacts, distortions, or rendering defects?'' ($p_\text{yes}$) & \texttt{prob} & 1 \\
\bottomrule
\end{tabular}
\end{table*}

\subsection{Ablations as a Best-of-K selector}
\label{app:abl_bok}
To see how the three components affect a downstream use, we also apply the three variants as Best-of-$K$ selectors on the general BoK benchmarks of \cref{app:bok}. The candidate pool is Qwen-Image-Edit-2511 with 32 samples per item (nested pick@$K$, $K\in\{8,16,32\}$), and the judges are those of \cref{tab:bok_general}. All selectors are compared on the same items: an item is used only if the judge output was parsed for every selector's pick. All variants use the same scoring model (Qwen3.8-27B-FP8) and decision rule as ours.(\cref{tab:abl_bok}).

\begin{table*}[t]
\centering
\small
\setlength{\tabcolsep}{3.2pt}
\begin{tabular}{l ccc ccc ccc ccc ccc}
\toprule
& \multicolumn{3}{c}{GEdit-EN O $\uparrow$} & \multicolumn{3}{c}{ImgEdit $\uparrow$} & \multicolumn{3}{c}{CE-Bench O $\uparrow$} & \multicolumn{3}{c}{PICA Acc. (\%) $\uparrow$} & \multicolumn{3}{c}{PICA Cons. (dB) $\uparrow$} \\
\cmidrule(lr){2-4}\cmidrule(lr){5-7}\cmidrule(lr){8-10}\cmidrule(lr){11-13}\cmidrule(lr){14-16}
Selector & 8 & 16 & 32 & 8 & 16 & 32 & 8 & 16 & 32 & 8 & 16 & 32 & 8 & 16 & 32 \\
\midrule
First candidate ($K{=}1$) & 7.29 & 7.29 & 7.29 & 3.67 & 3.67 & 3.67 & 77.7 & 77.7 & 77.7 & 53.7 & 53.7 & 53.7 & 17.08 & 17.08 & 17.08 \\
\textbf{Ours (full)} & 7.47 & 7.50 & 7.56 & 3.69 & 3.70 & 3.70 & 78.7 & 78.7 & 78.6 & 56.6 & 54.9 & 55.3 & \textbf{18.12} & 18.30 & \textbf{18.53} \\
\midrule
(a) w/o specialized tools & 7.49 & \textbf{7.59} & 7.52 & \textbf{3.74} & \textbf{3.73} & \textbf{3.76} & \textbf{78.8} & \textbf{78.9} & \textbf{78.8} & 54.9 & 53.9 & 55.3 & 17.34 & 17.39 & 17.62 \\
(b) w/o gating & \textbf{7.54} & 7.58 & 7.56 & 3.70 & 3.70 & 3.70 & 78.0 & 77.9 & 77.9 & \textbf{57.0} & \textbf{57.1} & \textbf{56.7} & 17.72 & 17.82 & 17.88 \\
(c) Fixed checks & 7.53 & 7.56 & \textbf{7.61} & 3.68 & 3.68 & 3.66 & 78.3 & 77.7 & 77.7 & 54.2 & 54.5 & 53.9 & 17.86 & \textbf{18.35} & 18.41 \\
\bottomrule
\end{tabular}
\caption{Component ablation of the verifier as a Best-of-$K$ selector (Qwen-Image-Edit-2511, 32 samples per item, $K\in\{8,16,32\}$). Top: score of the selected candidate (best selector per column in bold).}
\label{tab:abl_bok}
\end{table*}


\paragraph{Specialized tools mainly improve preservation.}
Replacing the measurement tools by VQA checks (a) lowers PICA consistency by 0.78--0.92\,dB at every $K$, but leaves instruction following unchanged: CE-Bench, PICA accuracy, GEdit-EN and ImgEdit are within noise, and (a) is nominally ahead on ImgEdit. Our hypothesis is that a VLM can judge whether the requested change happened about as well as the full verifier, but does not resolve one- or two-pixel shifts, color drift and small unintended changes outside the edited region, which the change-map, alignment and similarity tools measure directly.

\paragraph{Gating improves preservation at a cost in compliance.}
With a weighted mean (b), a failed gate-pass preservation check is averaged with the other checks instead of capping the score. PICA consistency drops by 0.40--0.65\,dB at every $K$, and CE-Bench is 0.7--0.8 lower. Gating is conservative, however: the weighted mean is better on PICA accuracy. We hypothesize that gating rejects bolder candidates that fully execute the instruction but slightly violate preservation; it therefore trades some instruction compliance for faithfulness, which is the intended operating point for data curation.

\paragraph{Per-pair recipes add instruction-specific checks.}
The fixed recipe (c) contains generic preservation checks (preservation VQA, edge preservation and the shared preservation checks), and it matches ours on PICA consistency. It cannot check whether the specific instruction was executed (\eg that a named object is removed or recolored). Ours is better on CE-Bench and on PICA accuracy.

\paragraph{Where the components do not help.}
On GEdit-EN and ImgEdit, no variant is significantly worse than the full verifier; all differences are within $\pm0.1$. Two explanations are possible: these judges mainly reward instruction compliance and visual quality, which a VLM-only or fixed-recipe verifier already captures; and the attainable gain over the first candidate is small on these benchmarks, which leaves little room to separate selectors.

\section{Best-of-K Selection}
\label{app:bok}

\subsection{Candidates and selection}
For each source--instruction pair we generate 32 candidates per editor with different seeds and the editor's official sampler settings, and build one recipe per pair.
pick@$K$ selects the highest-scoring among the \emph{first} $K$ candidates, so the pools are nested across $K\in\{2,4,8,16,32\}$ and $K{=}1$ is the shared first candidate; ties go to the earliest candidate.
Baselines score each candidate independently: direct VLM judge (Qwen3.8-27B, 0--10 score), VIEScore (Qwen3.8-27B backbone), EditReward-Qwen, EditReward-MiMo and EditScore-7B, all with official prompts.
When all candidates of our verifier fail a hard requirement, the capped score (\cref{eq:supp_cap}) still ranks them.
Candidate pools: the general benchmarks (\cref{tab:bok_general}) use Qwen-Image-Edit-2511; SpatialEdit-Bench (\cref{tab:bok_spatialedit}) pools Qwen-Image-Edit-2511, FireRed-Image-Edit-1.1 and SpatialEdit-16B; the human study (\cref{tab:bok_human}) pools Qwen-Image-2.1 and FLUX.2-klein-4B. The eight-editor pilot additionally uses FLUX.2-klein-base-4B, FLUX.1 Kontext [dev], LongCat-Image-Edit and InstructPix2Pix (5 benchmarks, 7,941 items). Sampler settings are listed in \cref{tab:bok_samplers}. Inputs are resized to a long side of 1024 pixels, rounded to a multiple of 32.

\begin{table}[t]
\centering\small
\caption{Sampler settings of the best-of-$K$ editors (official defaults).}
\label{tab:bok_samplers}
\setlength{\tabcolsep}{3pt}
\resizebox{\linewidth}{!}{%
\begin{tabular}{lcc}
\toprule
Editor & Steps & Guidance \\
\midrule
Qwen-Image-Edit-2511 & 20 & true-CFG 4.0 \\
FireRed-Image-Edit-1.1 & 20 & CFG 4.0 \\
Qwen-Image-2.1 & 40 & -- \\
FLUX.2-klein-4B & 4 & CFG 1.0 \\
FLUX.2-klein-base-4B & 50 & CFG 4.0 \\
FLUX.1 Kontext [dev] & 28 & guidance 2.5 \\
LongCat-Image-Edit & 30 & CFG 4.5 \\
InstructPix2Pix (512 px) & 50 & text 7.5 / image 1.5 \\
SpatialEdit-16B & 10 (DPM2) & CFG 5.0 \\
\bottomrule
\end{tabular}}
\end{table}

\begin{table*}[t]
\centering\small
\caption{Best-of-$K$ on SpatialEdit-Bench (official metric, $\uparrow$), pooled over three editors (600 items).}
\label{tab:bok_spatialedit}
\begin{tabular}{lcccccc}
\toprule
Selector & $K{=}1$ & 2 & 4 & 8 & 16 & 32 \\
\midrule
VIEScore & .326 & .338 & .341 & .338 & .338 & .337 \\
EditScore-7B & .326 & .332 & .314 & .305 & .319 & .317 \\
EditReward-MiMo & .326 & .333 & .329 & .344 & .344 & .343 \\
EditReward-Qwen & .326 & .342 & .338 & .336 & .354 & .364 \\
Ours & .326 & \textbf{.357} & \textbf{.364} & \textbf{.399} & \textbf{.410} & \textbf{.419} \\
\bottomrule
\end{tabular}
\end{table*}

\begin{table*}[t]
\centering
\small
\caption{Best-of-$K$ selection on general editing benchmarks. Pool: 32 Qwen-Image-Edit-2511 samples per item; pick@$K$ uses the first $K$ (nested). Scores of the picked candidate, judged by Qwen2.5-VL-72B (open stand-in for the official GPT judges): GEdit-Bench-EN VIEScore O (0--10), ImgEdit-Bench Basic overall (1--5), ConceptEdit-Bench O (0--100), PICABench accuracy (\%) and consistency (PSNR, dB). $K{=}1$ is the shared first candidate. n = GEdit O 267, ImgEdit 232, CE O 280, PICA Acc 257, PICA Con 246. Best per column in bold.}
\label{tab:bok_general}
\setlength{\tabcolsep}{3pt}
\resizebox{\textwidth}{!}{%
\begin{tabular}{l|ccc|ccc|ccc|ccc|ccc}
\toprule
 & \multicolumn{3}{c|}{GEdit O} & \multicolumn{3}{c|}{ImgEdit} & \multicolumn{3}{c|}{CE O} & \multicolumn{3}{c|}{PICA Acc} & \multicolumn{3}{c}{PICA Con} \\
Selector & $K{=}8$ & $K{=}16$ & $K{=}32$ & $K{=}8$ & $K{=}16$ & $K{=}32$ & $K{=}8$ & $K{=}16$ & $K{=}32$ & $K{=}8$ & $K{=}16$ & $K{=}32$ & $K{=}8$ & $K{=}16$ & $K{=}32$ \\
\midrule
First candidate ($K{=}1$) & \multicolumn{3}{c|}{7.29} & \multicolumn{3}{c|}{3.67} & \multicolumn{3}{c|}{77.8} & \multicolumn{3}{c|}{53.7} & \multicolumn{3}{c}{17.08} \\
\midrule
Agentic verifier (ours) & 7.47 & 7.50 & 7.56 & 3.70 & 3.70 & 3.71 & 78.7 & 78.7 & 78.4 & \textbf{56.6} & 54.9 & 55.3 & \textbf{18.12} & \textbf{18.30} & \textbf{18.53} \\
Direct VLM judge (Qwen3.8) & 7.42 & 7.47 & 7.44 & 3.67 & 3.69 & 3.70 & 78.3 & 78.4 & 78.5 & 55.7 & 55.6 & 55.5 & 17.23 & 17.29 & 17.20 \\
EditReward-Qwen & \textbf{7.49} & \textbf{7.58} & \textbf{7.59} & \textbf{3.74} & 3.67 & 3.73 & 78.3 & \textbf{79.1} & 78.9 & 56.1 & 54.1 & 55.2 & 17.36 & 17.42 & 17.50 \\
EditReward-MiMo & 7.40 & 7.51 & 7.48 & \textbf{3.74} & \textbf{3.73} & \textbf{3.75} & \textbf{78.9} & 79.0 & \textbf{79.0} & 54.9 & 55.6 & 56.0 & 17.16 & 17.00 & 17.04 \\
EditScore-7B & 7.44 & 7.43 & 7.46 & 3.68 & 3.67 & 3.67 & 78.5 & 78.6 & 78.5 & 56.1 & \textbf{56.5} & \textbf{56.4} & 17.12 & 16.95 & 16.98 \\
\bottomrule
\end{tabular}}
\end{table*}

\subsection{Benchmarks and metrics}
\begin{itemize}
\item \textbf{SpatialEdit-Bench}: 200 items per editor (Qwen-Image-Edit-2511, FireRed, SpatialEdit-16B; 600 pooled), official metric (camera viewpoint error via VGGT, object-move metrics, semantic terms judged by Qwen3.8-27B; robust to a Gemini-2.5-Flash judge).
\item \textbf{PICABench}: 257 items; accuracy (\%) and consistency (PSNR in dB on non-edited regions, 246 items with masks).
\item \textbf{GEdit-Bench-EN}: 267 items; VIEScore overall (0--10) with Qwen2.5-VL-72B.
\item \textbf{ImgEdit-Bench} (Basic): 232 items; overall (1--5).
\item \textbf{ConceptEdit-Bench (CE)}: 280 items; overall (0--100), Qwen2.5-VL-72B judge.
\end{itemize}
Benchmark reference images, masks and judges are used only to evaluate the selected candidate, never by the verifier.
We use the open Qwen2.5-VL-72B judge in place of GPT judges.

At $K{=}32$ our verifier exceeds every baseline.
\Cref{tab:bok_general} reports the general benchmarks (Qwen-Image-Edit-2511 pool).
On general-quality benchmarks (GEdit, ImgEdit, CE) all selectors are within a few tenths of each other, while on preservation (PICA consistency) our verifier reaches 18.53\,dB at $K=32$, compared with 17.50\,dB for the strongest baseline at that candidate budget.


\subsection{Human preference study}
We compare each selected candidate with the shared first candidate using blind A/B judgments. The study uses Qwen-Image-2.1 and FLUX.2-klein-4B candidates and contains 533 labels on 512 comparisons from 51 source--instruction groups.
Raters see the source, the instruction and the two edits in random left/right order and choose A, B or tie; ties count 0.5 in the win rate.
Intervals are computed by bootstrapping source--instruction groups.
The 51 groups (27 Qwen-Image-2.1, 24 FLUX.2-klein; spread over five instruction sources) are sampled from the episodes for which all five selectors are available. Each group contributes all 20 cells (5 selectors $\times$ $K\in\{2,4,8,16\}$), i.e.\ 1,020 cells. In 35 cells the selector picks the first candidate itself; these are scored as ties without annotation. Different selectors often pick the same candidate, so the remaining 985 cells map to 512 unique comparisons, and each label is shared by all cells that map to it.
Two raters took part: the primary annotator labelled all 512 comparisons, and a second rater independently labelled 21 of them; where both labelled a comparison, both labels are counted.
The point estimate for our verifier rises from $0.37$ at $K=2$ to $0.52$ at $K=16$.

\begin{table*}[t]\centering\small
\caption{Human preference for the candidate selected from $K$ edits over the shared first candidate. Ties count as half a win; $0.5$ indicates equal preference. Brackets give 95\% bootstrap intervals over 51 source--instruction groups. The study contains 533 labels on 512 comparisons across Qwen-Image-2.1 and FLUX.2-klein-4B candidates.}
\label{tab:bok_human}
\begin{tabular}{lcccc}
\toprule
Selector & $K{=}2$ & $K{=}4$ & $K{=}8$ & $K{=}16$ \\
\midrule
\multicolumn{5}{l}{\emph{Human win rate of pick@$K$ vs.\ $K{=}1$ pick ($\uparrow$)}} \\
Agentic verifier (ours) & 0.37 & 0.46 & 0.51 & 0.52 \\
Direct VLM judge (Qwen3.8) & 0.40 & 0.45 & 0.51 & 0.43 \\
EditReward-Qwen & 0.38 & 0.38 & 0.48 & 0.36 \\
EditScore-7B & 0.39 & 0.38 & 0.44 & 0.41 \\
EditReward-MiMo & 0.44 & 0.43 & 0.49 & 0.38 \\
\bottomrule
\end{tabular}
\end{table*}

\subsection{Qualitative examples}
\begin{figure*}[t]
\centering
\includegraphics[width=0.95\linewidth]{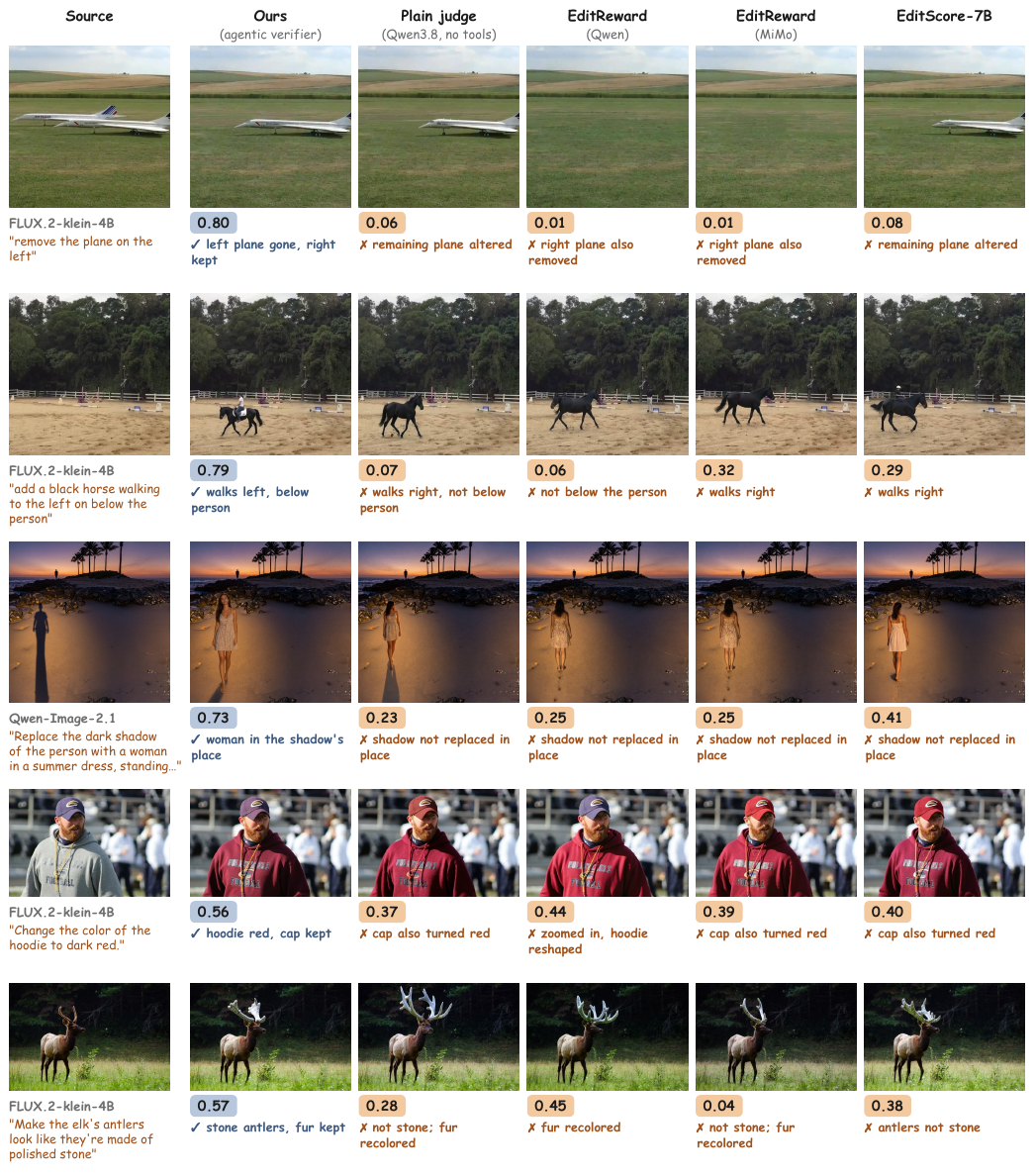}
\caption{Best-of-$K$ selection from the same 32 candidates per row (editor under the source). Each column shows the candidate picked by one selector; the score is our verifier's score of that candidate.}
\label{fig:supp_bok_examples}
\end{figure*}

\Cref{fig:supp_bok_examples} compares, for the same pool of $K{=}32$ candidates, the candidate picked by our verifier with the candidates picked by each baseline selector.

\section{Supervised Fine-Tuning on Verified Data}
\label{app:sft}
\paragraph{Data.}
\emph{Ours} uses the verifier-kept pairs of the four release sources (ConceptEdit, NHR-Edit, ScaleEdit, PICA); \emph{Random} draws the same number $N$ of pairs uniformly (fixed seed) from all scored pairs of the same pool.
Both arms apply the same benchmark-deduplication blocklist and decode filters, so they differ only in the selection.
Both arms contain $N=711{,}388$ pairs, i.e.\ all retained pairs (Ours: 298,512 ConceptEdit, 210,876 NHR-Edit, 188,727 ScaleEdit and 13,273 PICA). Random takes the first $N$ pairs of a seeded shuffle (seed 12345) of the 1,759,145 scored pairs that pass the same filters. The arms share 288,178 pairs (40.5\%), so 59.5\% of the training data differs.

\paragraph{Training.}
Within each editor, the verified-data and random-data runs use the same training settings. We adapt attention projections using LoRA, including UNet attention for InstructPix2Pix. Images preserve their native aspect ratio through resolution buckets with a target area of $512^2$ pixels. The common settings are listed in \cref{tab:sft_settings}.

\begin{table}[t]
\centering\small
\caption{Common SFT settings for the verified and random subsets.}
\label{tab:sft_settings}
\resizebox{\linewidth}{!}{%
\begin{tabular}{ll}
\toprule
Setting & Value \\
\midrule
LoRA rank / scaling parameter & 64 / 64 \\
Optimizer & AdamW \\
Learning rate & $5\times10^{-5}$ \\
Adam coefficients & $(0.9,0.999)$ \\
Weight decay / gradient clipping & 0.01 / 1.0 \\
Global batch size & 128 \\
Warmup & 200 steps \\
Decay & Cosine over the final 20\% \\
Training duration & $\lceil 4N/128\rceil=22{,}231$ steps ($\approx$4 epochs) \\
Hardware & 8-GPU nodes (A100/H100/H200) \\
\bottomrule
\end{tabular}}
\end{table}

Timestep sampling is logit-normal with parameters $(0,1)$, except for InstructPix2Pix, which uses uniform sampling with an $\varepsilon$-prediction objective. On a single node, the global batch consists of one pair per GPU with 16 gradient-accumulation steps; multi-node runs reduce the accumulation steps to keep the global batch at 128. We evaluate the final checkpoint. The FLUX.1 Kontext and BAGEL results in \cref{tab:sft_abs} use one epoch (5,558 steps).

\paragraph{Inference settings.}
Qwen-Image-Edit-2511 uses 40 steps and true-CFG 4; FLUX.2-klein uses 50 steps and CFG 4; FLUX.1 Kontext uses 28 steps and guidance 2.5; Step1X-Edit v1.1 uses 28 steps and CFG 6; and InstructPix2Pix uses 100 steps, text CFG 7.5, and image CFG 1.5. Qwen-Image-Edit-2511 and BAGEL use a LoRA inference scale of 0.5 in both training-data conditions.
Model-specific exceptions: Qwen-Image-Edit-2511 and FLUX.1 Kontext are trained and evaluated at their native resolution of about 1\,MP (target area $1024^2$; Kontext uses its preferred resolution list) rather than $512^2$. FLUX.1 Kontext and BAGEL are trained for one epoch. The FLUX.2-klein row uses the undistilled FLUX.2-klein-base-4B. BAGEL uses 50 steps and CFG 4 at inference.
The LoRA inference scale was not tuned per arm. At scale 1.0, both the verified and the random LoRAs of Qwen-Image-Edit-2511 and BAGEL lowered perceptual quality and in-domain CE-Bench scores relative to the base model. We therefore halved the scale for both arms of these two editors and ran the evaluation with otherwise identical generation settings.

\paragraph{Evaluation.}
GEdit-Bench-EN (606 items) is judged by Qwen2.5-VL-72B with the official Step1X prompts; ImgEdit-Bench by ImgEdit-Judge with the official prompts and parser.
Published numbers use GPT-4.1/GPT-4o judges and are not comparable.
Differences are reported with paired bootstrap 95\% CIs over items.


\begin{table}[t]
\centering\small
\caption{Absolute SFT results (Base / Random / EditReward / Ours). GEdit-Bench-EN overall (0--10) and ImgEdit-Bench Basic overall (1--5). EditReward: top-$k$ pairs per dataset ranked by EditReward-Qwen2.5-VL-7B, $k$ matched to Ours. $^\ddagger$LoRA scale 0.5 at inference.}
\label{tab:sft_abs}
\setlength{\tabcolsep}{3pt}
\resizebox{\linewidth}{!}{%
\begin{tabular}{lcc}
\toprule
Editor & GEdit O & ImgEdit \\
\midrule
InstructPix2Pix & 4.15 / 4.14 / \textbf{4.58} / 4.51 & \textbf{2.95} / 2.17 / 2.26 / 2.24 \\
FLUX.1 Kontext [dev] (1 ep) & 5.71 / \textbf{6.37} / 6.18 / 6.25 & 3.68 / 3.71 / 3.69 / \textbf{3.73} \\
FLUX.2-klein-base-4B$^\ddagger$ & 6.71 / \textbf{7.03} / \textbf{7.03} / 6.98 & 3.65 / 3.74 / 3.72 / \textbf{3.74} \\
Step1X-Edit v1.1 & 6.92 / 7.10 / 7.08 / \textbf{7.12} & 3.65 / 3.68 / 3.65 / \textbf{3.71} \\
Qwen-Image-Edit-2511$^\ddagger$ & 7.21 / 7.33 / 7.27 / \textbf{7.34} & 3.97 / 3.94 / 3.97 / \textbf{4.04} \\
BAGEL (1 ep)$^\ddagger$ & 6.62 / \textbf{6.94} / 6.91 / 6.90 & 3.33 / 3.40 / 3.41 / \textbf{3.44} \\
\bottomrule
\end{tabular}}
\end{table}

\begin{table*}[t]
\centering\small
\caption{Detailed SFT results. GEdit-Bench-EN: semantic consistency (SC), perceptual quality (PQ) and overall (O), 0--10. ImgEdit-Bench Basic: per-category scores and overall (Ov.), 1--5. Arms: Base (no fine-tuning), Random, EditReward (top-$k$ per dataset by EditReward-Qwen2.5-VL-7B, $k$ matched to Ours) and Ours. \textbf{Bold}: best arm per editor (compared before rounding). $^\ddagger$LoRA scale 0.5 at inference.}
\label{tab:sft_holistic}
\setlength{\tabcolsep}{3pt}
\resizebox{\linewidth}{!}{%
\begin{tabular}{l ccc c cccccccccc}
\toprule
& \multicolumn{3}{c}{GEdit-Bench-EN} && \multicolumn{10}{c}{ImgEdit-Bench} \\
\cmidrule{2-4}\cmidrule{6-15}
Arm & SC & PQ & O && Add & Adjust & Extract & Replace & Remove & Bg. & Style & Compose & Action & Ov. \\
\midrule
\multicolumn{15}{l}{\textit{InstructPix2Pix}} \\
\quad Base & 4.26 & \textbf{6.85} & 4.15 && \textbf{3.12} & \textbf{3.01} & \textbf{3.71} & \textbf{2.44} & \textbf{1.93} & \textbf{3.10} & \textbf{2.39} & \textbf{3.22} & \textbf{3.61} & \textbf{2.95} \\
\quad Random & 4.49 & 5.15 & 4.14 && 2.45 & 1.64 & 2.26 & 1.96 & 1.70 & 2.80 & 2.09 & 2.13 & 2.48 & 2.17 \\
\quad EditReward & \textbf{4.94} & 5.58 & \textbf{4.58} && 2.57 & 1.81 & 2.27 & 2.04 & 1.77 & 2.85 & 2.20 & 2.34 & 2.48 & 2.26 \\
\quad Ours & 4.91 & 5.56 & 4.51 && 2.60 & 1.73 & 2.36 & 2.06 & 1.74 & 2.73 & 1.98 & 2.20 & 2.75 & 2.24 \\
\midrule
\multicolumn{15}{l}{\textit{FLUX.1 Kontext [dev] (1 ep)}} \\
\quad Base & 5.96 & 7.25 & 5.71 && \textbf{4.47} & 3.47 & \textbf{3.96} & 3.17 & 3.85 & 3.99 & 2.68 & \textbf{3.54} & \textbf{4.01} & 3.68 \\
\quad Random & \textbf{6.55} & 7.38 & \textbf{6.37} && 4.05 & \textbf{3.96} & 3.78 & 3.23 & 3.89 & 4.02 & \textbf{2.99} & 3.52 & 3.98 & 3.71 \\
\quad EditReward & 6.36 & \textbf{7.41} & 6.18 && 4.20 & 3.86 & 3.62 & \textbf{3.29} & 3.95 & 4.03 & 2.99 & 3.39 & 3.93 & 3.69 \\
\quad Ours & 6.45 & 7.35 & 6.25 && 4.38 & 3.77 & 3.86 & 3.22 & \textbf{3.97} & \textbf{4.04} & 2.95 & 3.44 & 3.96 & \textbf{3.73} \\
\midrule
\multicolumn{15}{l}{\textit{FLUX.2-klein-base-4B$^\ddagger$}} \\
\quad Base & 6.90 & 7.29 & 6.71 && \textbf{4.79} & \textbf{3.42} & \textbf{4.24} & 3.29 & 3.55 & 3.83 & 2.62 & 3.17 & 3.91 & 3.65 \\
\quad Random & \textbf{7.25} & 7.32 & \textbf{7.03} && \textbf{4.79} & 3.17 & 4.13 & 3.34 & \textbf{4.04} & 3.87 & \textbf{3.01} & 3.20 & \textbf{4.08} & 3.74 \\
\quad EditReward & 7.24 & \textbf{7.33} & \textbf{7.03} && 4.78 & 3.42 & 4.05 & 3.10 & 3.91 & 4.01 & 2.91 & \textbf{3.30} & 3.96 & 3.72 \\
\quad Ours & 7.21 & 7.30 & 6.98 && 4.73 & 3.26 & 4.01 & \textbf{3.35} & 3.98 & \textbf{4.11} & 2.94 & \textbf{3.30} & 4.00 & \textbf{3.74} \\
\midrule
\multicolumn{15}{l}{\textit{Step1X-Edit v1.1}} \\
\quad Base & 7.16 & \textbf{7.29} & 6.92 && 4.61 & 3.59 & 3.44 & \textbf{3.13} & 3.96 & 3.97 & 2.80 & \textbf{3.44} & 3.86 & 3.65 \\
\quad Random & 7.44 & 7.11 & 7.10 && 4.55 & 3.44 & \textbf{4.14} & 2.88 & \textbf{4.02} & \textbf{4.04} & 2.83 & 3.26 & \textbf{3.96} & 3.68 \\
\quad EditReward & 7.47 & 7.05 & 7.08 && \textbf{4.71} & \textbf{3.62} & 3.71 & 2.94 & 3.75 & 4.02 & 2.77 & 3.37 & 3.96 & 3.65 \\
\quad Ours & \textbf{7.48} & 7.08 & \textbf{7.12} && 4.67 & 3.46 & 4.08 & 3.07 & 3.91 & 3.98 & \textbf{2.85} & 3.41 & 3.95 & \textbf{3.71} \\
\midrule
\multicolumn{15}{l}{\textit{Qwen-Image-Edit-2511$^\ddagger$}} \\
\quad Base & 7.43 & \textbf{7.49} & 7.21 && 4.75 & \textbf{4.15} & 4.48 & \textbf{3.43} & 4.29 & 4.25 & 2.83 & 3.59 & 3.97 & 3.97 \\
\quad Random & 7.57 & 7.45 & 7.33 && \textbf{4.79} & 4.08 & 4.47 & 3.29 & 4.25 & 4.24 & 3.00 & 3.44 & 3.92 & 3.94 \\
\quad EditReward & 7.52 & 7.45 & 7.27 && 4.78 & 4.11 & 4.45 & 3.18 & 4.21 & 4.28 & 3.09 & 3.56 & 4.08 & 3.97 \\
\quad Ours & \textbf{7.57} & 7.46 & \textbf{7.34} && 4.75 & 4.11 & \textbf{4.51} & 3.38 & \textbf{4.36} & \textbf{4.36} & \textbf{3.13} & \textbf{3.63} & \textbf{4.08} & \textbf{4.04} \\
\midrule
\multicolumn{15}{l}{\textit{BAGEL (1 ep)$^\ddagger$}} \\
\quad Base & 6.95 & 6.95 & 6.62 && 3.95 & 3.34 & 2.81 & \textbf{3.12} & \textbf{3.49} & 3.72 & 2.41 & 3.13 & 3.96 & 3.33 \\
\quad Random & \textbf{7.35} & 6.94 & \textbf{6.94} && 4.43 & 3.33 & 3.77 & 2.79 & 2.85 & \textbf{3.75} & 2.40 & \textbf{3.28} & \textbf{3.98} & 3.40 \\
\quad EditReward & 7.31 & \textbf{6.96} & 6.91 && 4.28 & \textbf{3.45} & 3.57 & 2.82 & 3.06 & 3.66 & \textbf{2.65} & \textbf{3.28} & 3.88 & 3.41 \\
\quad Ours & 7.32 & 6.91 & 6.90 && \textbf{4.54} & 3.32 & \textbf{3.92} & 2.79 & 3.02 & 3.62 & 2.55 & 3.22 & 3.96 & \textbf{3.44} \\
\bottomrule
\end{tabular}}
\end{table*}

\Cref{tab:sft_abs} gives the absolute scores and \cref{tab:sft_holistic} breaks them down by sub-score and edit category. Fine-tuning on any arm lowers InstructPix2Pix's ImgEdit score relative to its base model, mostly through perceptual quality, although verified data lowers it less than random data.

We also compare against a learned-reward filter that keeps the same number of pairs per dataset, ranked by EditReward. 
Both benchmarks are scored by VLM judges (Qwen2.5-VL-72B for GEdit, ImgEdit-Judge for ImgEdit), which assign one holistic score per edit.
On ImgEdit, verified data beats random data for all six editors and beats EditReward for five. The gain over EditReward is significant for Qwen-Image-Edit and borderline for Step1X-Edit. The per-category breakdown shows where the gain comes from. Verified data leads EditReward on extract and action, and on replace and remove. These are object-level edits, where the gate-pass checks for instruction fidelity and preservation of unedited content are most specific: they reject pairs in which the wrong object is changed or the surrounding content drifts. ImgEdit's rubrics score exactly these properties, which we believe is why verified data helps most there.
Verified data is weaker in two places. It trails EditReward on adjust for every editor, and on GEdit perceptual quality for four editors, significantly for FLUX.1 Kontext. We attribute both to what each filter rewards. EditReward is trained on human preferences, which favor visually appealing and clearly visible edits, so its top-ranked pairs have polished targets. Our verifier admits or rejects a pair with minimal scoring on aesthetics, so it does not prefer the more polished of two correct targets. For adjust edits (color, material, lighting), a correct attribute change also alters nearby pixels such as shading and reflections; a possible reason for the gap is that the preservation checks reject some strong but correct attribute changes as drift, leaving fewer and milder adjust examples in the verified set.
On GEdit overall, verified data is statistically tied with EditReward for every editor, and no arm is consistently best. The main effect of fine-tuning on GEdit is a gain in semantic consistency over the base model. Selection therefore separates the arms less on GEdit than on ImgEdit, whose per-category rubrics weight preservation more heavily.

The VLM judges also limit how large the gap between filters can appear. As in best-of-$K$ selection (\cref{app:bok}), where all selectors are within a few tenths on VLM-judged benchmarks but our verifier leads clearly on pixel-level preservation, a holistic VLM score is insensitive to many errors our verifier is built to catch, such as small shifts in object position or scale and slight drift in unedited regions. Removing such pairs from the training data therefore yields little gain on these scores. EditReward is itself a VLM-based scorer, so the pairs it ranks highest are likely also the pairs that VLM judges rate highly; this shared preference may favor EditReward on both benchmarks independently of edit faithfulness.


\section{Reinforcement Learning with Verification Rewards}
\label{app:rl}

\subsection{General editing: Qwen-Image-Edit on CE-Bench}
\paragraph{Algorithm.}
We use DiffusionNFT (official implementation) with a Qwen-Image-Edit-2511 policy path.
Policy: LoRA rank 32, $\alpha$ 64 on the attention projections.
Hyperparameters follow the official configuration: $K=24$ samples per prompt, NFT $\beta=1.0$, KL weight to the frozen base $10^{-4}$, advantage clip 5 with global-std normalisation, 10 sampling steps (deterministic DPM2, noise level 0.7) without CFG, timestep fraction 0.99, EMA, AdamW lr $3\times10^{-4}$, resolution 512, seed 42.
Each step uses $G=12$ prompt groups (288 samples), on one 8-GPU node (6 for training, 2 serving the reward); both rewards share prompts, seeds, schedule and hardware, and are compared at the same step.
Both arms are compared at step 24, the checkpoint used for Table~3(a). A step takes $\sim$12 minutes, so each arm takes $\sim$5 hours ($\approx$38 H200 GPU-hours).

\paragraph{Prompts.}
About 4,000 (source, instruction) pairs from the raw ConceptEdit training set (square-resolution subsets), sampled by chunk without using any verifier decision, plus 64 held-out prompts for the in-training reward curve.
Prompts whose recipe cannot be constructed are removed from both arms.

\paragraph{Rewards.}
\emph{Ours}: the cached recipe of each prompt is executed on each sample; the reward is the score $s\in[0,1]$ (\cref{eq:supp_base} and \cref{eq:supp_cap}).
The recipe-construction agent is not called at reward time; fixed VLM tools may still be used by the recipe. In the measured setup, a candidate costs $\sim$2--3 GPU-seconds of tool execution.
\emph{Edit-R1}: the UniWorld-V2/Edit-R1 MLLM reward with the same Qwen3.8-27B backbone, reward $=\mathbb{E}[d]/5$ over the first-token distribution of digits 0--5.

\paragraph{Evaluation.}
CE-Bench (1,000 items), judged by Qwen2.5-VL-72B on instruction following (IF), visual quality (VQ) and non-edited-region consistency (NC), Overall = mean.

\paragraph{Component ablation as an RL reward.}
\label{app:abl_rl}
We train three more arms whose reward is one of the ablated verifiers of \cref{app:ablation}: (a) w/o specialized tools, (b) w/o gating and (c) fixed checks. Everything else (prompts, seeds, schedule, hardware, cached recipes where applicable) is identical to the ``Ours'' arm. 

\begin{table*}[t]
\centering
\small
\setlength{\tabcolsep}{4pt}
\begin{tabular}{l cccc cccc}
\toprule
& \multicolumn{4}{c}{Step 24} & \multicolumn{4}{c}{Step 50} \\
\cmidrule(lr){2-5}\cmidrule(lr){6-9}
Reward & IF & VQ & NC & O & IF & VQ & NC & O \\
\midrule
None (base) & 75.98 & 73.23 & 71.33 & 73.51 & 75.98 & 73.23 & 71.33 & 73.51 \\
Edit-R1 (MLLM) & 79.62 & 74.69 & 70.82 & 75.04 & 80.27 & 75.09 & 71.69 & 75.68 \\
\textbf{Ours (full)} & 79.26 & 74.34 & 72.02 & 75.21 & 79.05 & 74.50 & 72.35 & 75.30 \\
\midrule
(a) w/o spec.\ tools & 79.16 & 74.33 & 71.05 & 74.85 & 79.27 & 73.85 & 69.20 & 74.11 \\
(b) w/o gating & 77.47 & 73.01 & 68.70 & 73.06 & 73.36 & 69.02 & 61.03 & 67.80 \\
(c) Fixed checks & 78.79 & 74.29 & 71.95 & 75.01 & 79.10 & 74.16 & 71.34 & 74.87 \\
\bottomrule
\end{tabular}
\caption{Component ablation of the verifier as an RL reward (Qwen-Image-Edit-2511 + DiffusionNFT, CE-Bench, Qwen2.5-VL-72B judge, guidance 1; same setup as the in main paper.}
\label{tab:abl_rl}
\end{table*}

\paragraph{Without gating, the policy exploits the reward.}
The weighted-mean reward (b) is the only ablation that falls below the base model: at step 24 its NC is 2.63 points below the base. Our hypothesis is that, without the cap, a candidate that violates preservation can still obtain a high mean by satisfying the remaining checks (instruction VQA, quality, artifacts), so the policy is rewarded for regenerating the whole image. In Best-of-$K$ selection this only costs 0.4--0.65\,dB of PICA consistency (\cref{app:abl_bok}), because the candidates are fixed; under RL the policy actively moves towards these candidates and the effect compounds over steps.

\paragraph{Without specialized tools, preservation erodes over training.}
The VQA-only reward (a) matches ours on IF and VQ at both steps, but its NC is lower by 0.97. We hypothesize that the VQA model does not detect small shifts and drift outside the edited region (consistent with the PICA consistency gap in \cref{app:abl_bok}), so these changes are not penalized and accumulate as the policy is optimized.

\paragraph{Fixed checks are close to ours.}
The universal recipe (c) is within noise of ours on three metrics and only differs on NC. It keeps the gated preservation checks and the shared hard rules, which may be what prevents the drift seen in (a) and (b). That (c) is not worse on IF suggests that, for RL on CE-Bench, the generic ``edit applied'' VQA check already provides most of the instruction-following signal, and the instruction-specific checks of per-pair recipes matter less than in Best-of-$K$ selection (where ours is +1.0 CE-Bench over (c) at $K=16$).

\paragraph{Comparison with Edit-R1.}
At step 50, Edit-R1 reaches a higher IF than ours while its NC stays at the base level, and the Overall difference is not significant.

\begin{figure*}[t]
\centering
\includegraphics[ width=0.9\linewidth,
    height=0.9\textheight,
    keepaspectratio]{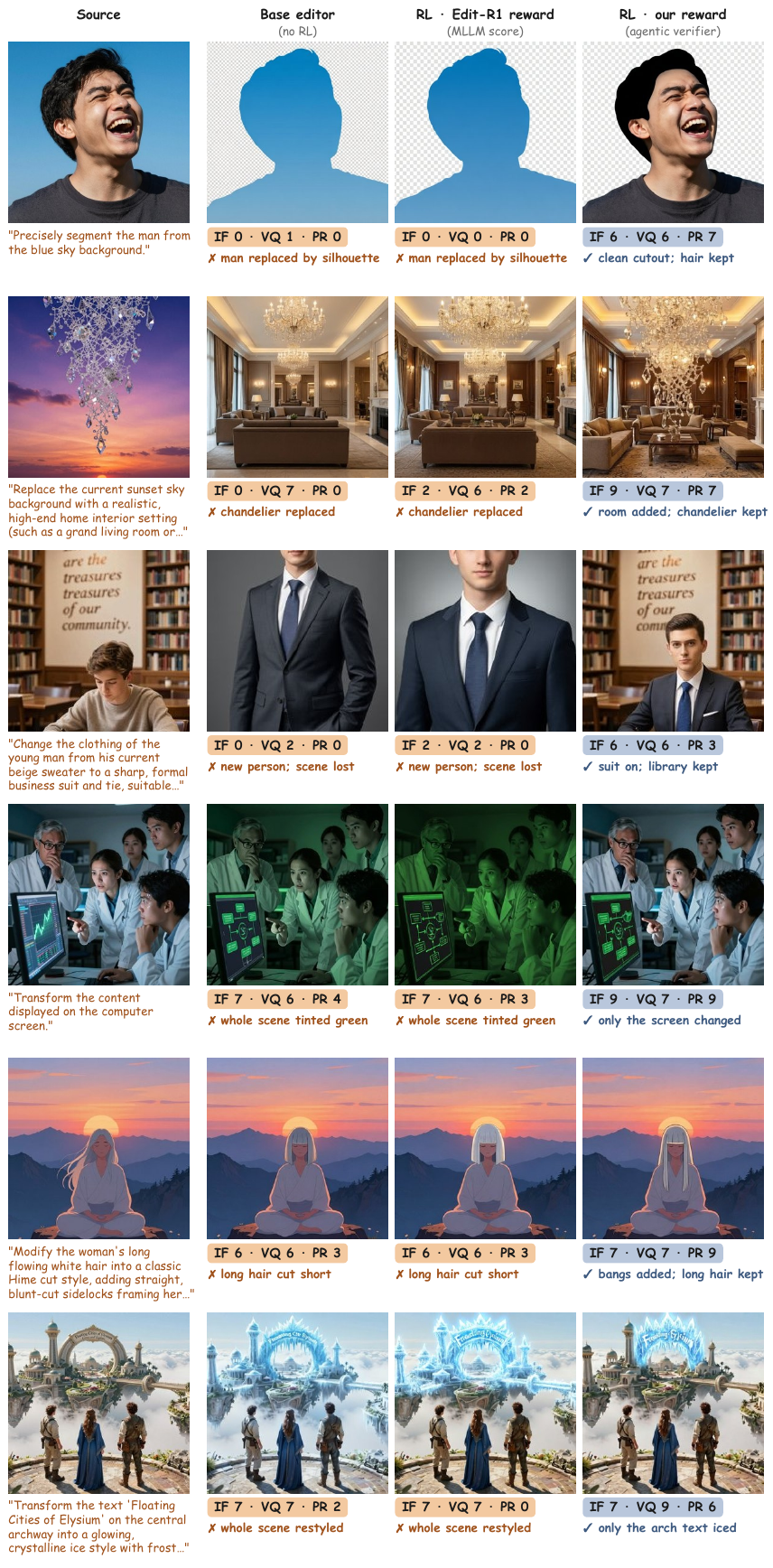}
\caption{RL on CE-Bench: outputs of Qwen-Image-Edit without RL, after RL with the Edit-R1 MLLM reward, and after RL with our verifier reward. Scores give the Qwen2.5-VL-72B judge scores (0--10) for instruction following (IF), visual quality (VQ) and preservation of non-edited regions (PR). In these examples the Edit-R1-trained model changes content outside the edited region.}
\label{fig:supp_rl_examples}
\end{figure*}

\Cref{fig:supp_rl_examples} shows CE-Bench outputs of the base model and of the two RL runs

\begin{table*}[t]
\centering
\small
\setlength{\tabcolsep}{3pt}
\begin{tabular}{l c ccc ccccc}
\toprule
Reward & Overall & SC & PR & Geom. & Rem. & Env. & Multi & Bg. & Other \\
\midrule
Starter (pre-RSI) & 60.1 & 8.43 & 5.08 & 0.67 & 64.6 & 55.4 & 65.9 & 70.7 & 43.8 \\
EditReward-Qwen & 64.6 & 8.33 & 6.45 & 0.98 & 69.9 & 59.7 & 71.1 & 78.2 & 43.8 \\
\textbf{Ours (full)} & \textbf{66.7} & 8.48 & 6.85 & 0.99 & 76.7 & 60.2 & 75.1 & 77.8 & 43.9 \\
\midrule
(a) w/o spec.\ tools & 62.3 & 8.38 & 5.56 & 0.73 & 76.5 & 55.5 & 70.2 & 69.5 & 40.0 \\
(b) w/o gating & 65.3 & 8.29 & 6.93 & 0.98 & 75.5 & 59.1 & 71.3 & 78.2 & 42.4 \\
(c) Fixed checks & 63.4 & 8.21 & 6.68 & 0.99 & 71.9 & 59.2 & 63.3 & 77.0 & 45.4 \\
\bottomrule
\end{tabular}
\caption{Component ablation of the verifier as the RSI reward, on the 120 held-out items of the test split. Overall: held-out score (0--100). SC, PR: judge scores (0--10) for instruction compliance and preservation; Geom.: programmatic geometry score (0--1, measured displacement of non-edited content). Per-category Overall: removal, environment/season, multi-object, background (24 items each) and the remaining categories (object replacement, motion/size, move; 24 items together).}
\label{tab:abl_rsi}
\end{table*}

\subsection{Camera control: FLUX.2-klein on SpatialEdit-Bench}
We train FLUX.2-klein-base-4B with DiffusionNFT on a 50k-instruction subset of the SpatialEdit-500K camera-control training split (disjoint from SpatialEdit-Bench), using the verifier score as the \emph{only} reward (no camera-specific reward model), on 16 GPUs: LoRA with EMA, 512\,px, $K=24$ samples $\times$ 48 prompt groups (1,152 samples per step), 4 sampling steps and KL weight $10^{-4}$. The reported checkpoint is step 430.
For camera edits the recipe agent typically uses \texttt{relative\_camera\_pose} (VGGT) to check the requested rotation/translation and preservation checks to keep scene content.
Evaluation uses the SpatialEdit-Bench camera split (452 items: 328 rotation, 124 distance) at 512 px with 4 sampling steps and seed 42.
We use the official SpatialEdit-Bench metrics. \emph{VE} (view error) is computed from VGGT-1B camera poses of the source, ground-truth and edited views: VE$_{xyz}$ is the camera-center error normalized by the ground-truth displacement, VE$_{ypr}$ is the geodesic rotation error between edited and ground-truth views divided by $90^\circ$, and VE is their mean. \emph{FE} (framing error) is computed from object detections: YOLO detects objects in the three images, and each box center is converted to a viewing ray with a pinhole model. Lower is better for both VE and FE.
Translation does not show a significant improvement. The predominance of rotation instructions and rotation checks is one possible explanation.

\section{Recursive Self-Improvement}
\label{app:rsi}

\subsection{Setup}
We use Flex-RSI: an improver LLM (Gemini) iteratively edits the code of an image-editing pipeline (prompt rewriting, choice and composition of editor calls, multi-step decomposition, registration/restoration post-processing, retries and selection) and keeps a change only if the pipeline's validation score improves.
The validation score is the mean feedback score of the reward under test on a validation split; the improver also sees the per-item feedback (for our verifier: the failed and lowest-scoring checks, \cref{app:feedback}; for baselines: their score and, if available, explanation).
All methods share the starter pipeline, editor, improver, number of rounds (15), budget (60 wall-hours / 640 GPU-hours) and selection rule (the final pipeline is the best-validation pipeline).
The starter pipeline is a single call to Qwen-Image-Edit-2509 with the 8-step Lightning LoRA (one sample, seed 0), and the editor available to the improver is the same model. The improver is Gemini-4-Argon.
The optimization data consist of a 50-item development split, for which the improver sees per-item feedback, and a 70-item validation split, for which it sees only the aggregate score. A change is accepted if the validation score rises by at least one point. Both splits are disjoint from the 280 held-out instructions.

\subsection{Evaluation}
Final pipelines are run on 280 held-out instructions (7 categories $\times$ 40: removal, object replacement, motion/size, move, environment/season, multi-object, background) that are never seen during optimization.
Scores combine a GLM-4.5V judge (instruction compliance and preservation, 0--10) with programmatic checks (e.g.\ measured displacement of non-edited content), scaled to 0--100.
The held-out evaluation is separate from reward computation during optimization. The held-out judge, GLM-4.5V, is also the backbone of one variant of our verifier (``Ours (GLM-4.5V)'') and of one plain-judge baseline (``Plain GLM-4.5V''); neither variant achieves the best overall score. The programmatic displacement checks of the evaluation measure the same property as our shared position check (\cref{app:hardrules}). The other rewards (EditReward, EditScore, VIEScore and the remaining plain judges) share no model with the evaluation.
For RSI reward evaluation, we add two checks for edits that
replace the entire background or environment. The first checks whether the original background remains outside the subject that should be preserved. This is a mandatory check: the source-background residue measure must not exceed $0.15$. The second checks for visible seams between the preserved subject and the new background. It contributes to the score but is not a mandatory pass condition. Apart from these two additions, we use the same frozen recipes.

\subsection{Component ablation as the RSI reward}
\label{app:abl_rsi}
We repeat RSI with each ablated verifier of \cref{app:ablation} as the reward, with the same starter, editor, improver, rounds, budget and selection rule as ``Ours''. Each variant was run once (one seed). The final pipelines are evaluated on the 120 held-out items of the test split, with the same judge and programmatic checks. \Cref{tab:abl_rsi} compares them with the starter, EditReward-Qwen and ours on the same 120 items.

\paragraph{Specialized tools give the pipeline a reason to register its output.}
With the VQA-only reward (a), the final pipeline gains only 2.3 points over the starter, against 6.7 for ours. The gap is almost entirely in preservation. Its geometry (0.73) stays close to the starter's (0.67), whereas every other reward reaches 0.98--0.99. Our hypothesis is that without the alignment and change-map tools the reward does not penalize the global shift and resampling of the editor's output, so the improver never needs to add the registration and compositing steps that the other pipelines adopt (\cref{fig:supp_traces_ok}); a VQA answer does not change when the whole image is shifted by a few pixels.

\paragraph{Gating has no significant effect in RSI.}
The weighted-mean reward (b) is 1.4 points below ours, with equal PR and geometry. Unlike RL, RSI changes the pipeline only through a small number of accepted code edits that must raise the mean validation score by at least one point, which may leave less room to exploit an ungated reward than gradient-based optimization does (\cref{app:abl_rl}). The nominal deficit is in the multi-object and motion/size items, where a single failed check is most likely to be averaged away.

\paragraph{Per-pair recipes matter for multi-object edits.}
The fixed-recipe reward (c) reaches the same preservation as ours (PR 6.68 vs.\ 6.85, geometry 0.99) but is 3.4 points lower overall. The difference is concentrated in multi-object instructions and in removal. Its single ``edit applied'' VQA question gives one score for a compound instruction, so the improver gets no feedback on which sub-edit failed and has no incentive to decompose compound instructions into sequential editor calls, one of the main structural changes found with our verifier.

\begin{table}[t]
\centering\small
\caption{Verification cost. The recipe is built once per instruction; each candidate edit is then checked by running the recipe's tools, without the LLM. Measured on 8-GPU H200 nodes running 96 episodes concurrently; the recipe agent is Qwen3.8-27B (FP8, vLLM). GPU time is the node's GPU time divided by the number of concurrent episodes.}
\label{tab:cost}
\setlength{\tabcolsep}{3pt}
\resizebox{\linewidth}{!}{%
\begin{tabular}{lccc}
\toprule
 & Wall time & GPU time & LLM tokens \\
 & & (GPU-seconds) & (input / output) \\
\midrule
\multicolumn{4}{l}{\emph{Once per instruction}} \\
\quad Build the recipe & $\sim$625\,s & $\sim$85 & 167k / 17.5k \\
\midrule
\multicolumn{4}{l}{\emph{Once per candidate edit}} \\
\quad Run the recipe's checks & $\sim$1\,s & 2--3 & none \\
\midrule
\multicolumn{4}{l}{\emph{Total per candidate}} \\
\quad 1 candidate per instruction & $\sim$626\,s & $\sim$88 & 167k / 17.5k \\
\quad 32 candidates per instruction & -- & $\sim$5 & 5.2k / 0.5k \\
\midrule
\multicolumn{4}{l}{\emph{Baselines (VLM judge, EditReward)}: one model call per candidate; no recipe to build.} \\
\bottomrule
\end{tabular}}
\end{table}

\subsection{Qualitative trajectories}
\begin{figure*}[t]
\centering
\includegraphics[width=0.8\linewidth]{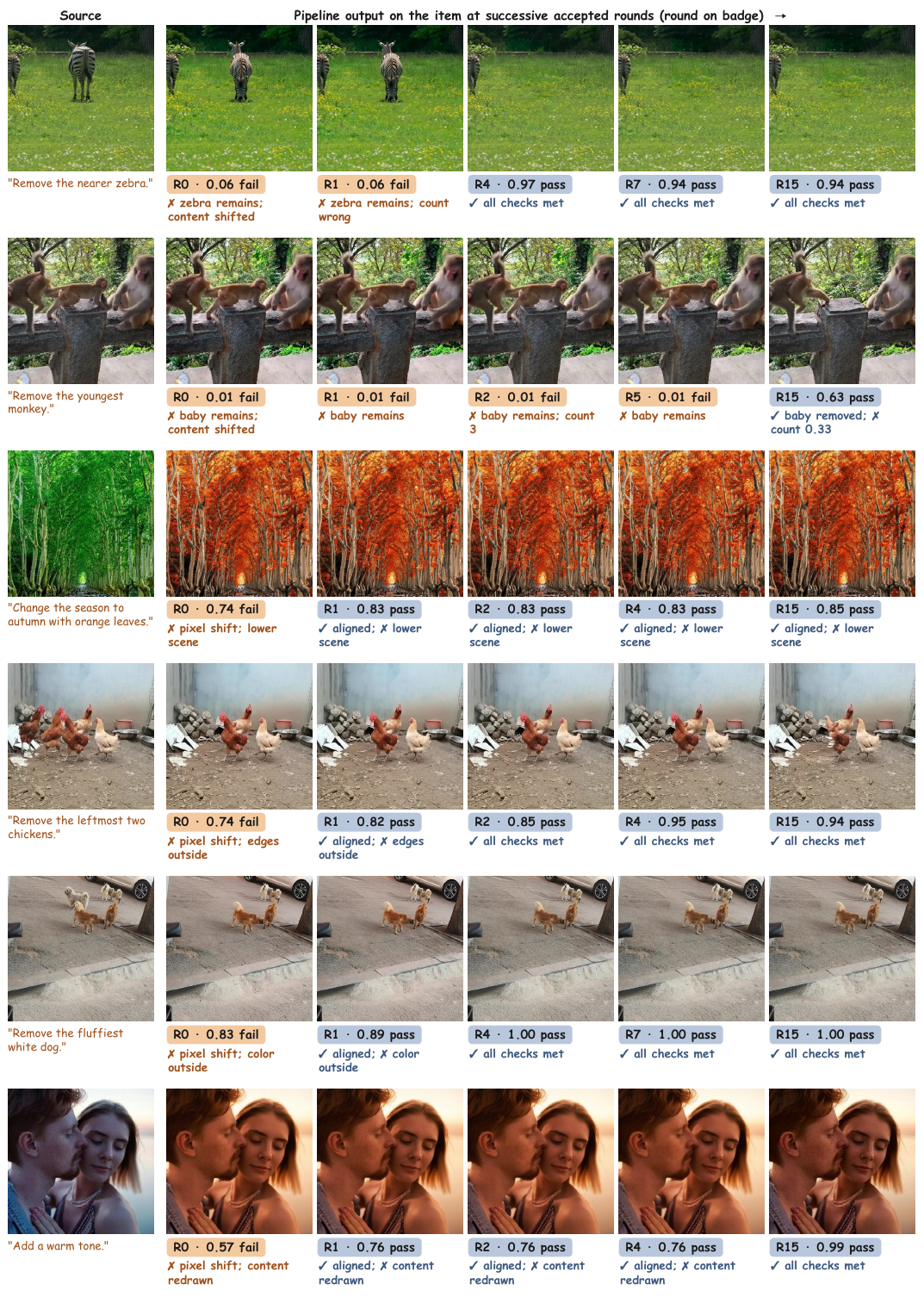}
\caption{Full RSI traces, successful items. Each row shows one validation item; columns are the output of the best pipeline after successive accepted rounds (round on the badge), with our verifier's score and decision and a summary of the feedback returned to the pipeline-writing agent ($\checkmark$: requirement met, $\times$: not met). Early rounds typically fail on the target object or on the pixel-shift hard rule; later rounds fix these by masking the edit to the grounded region and compositing it into the registered source.}
\label{fig:supp_traces_ok}
\end{figure*}

\begin{figure*}[t]
\centering
\includegraphics[width=0.85\linewidth]{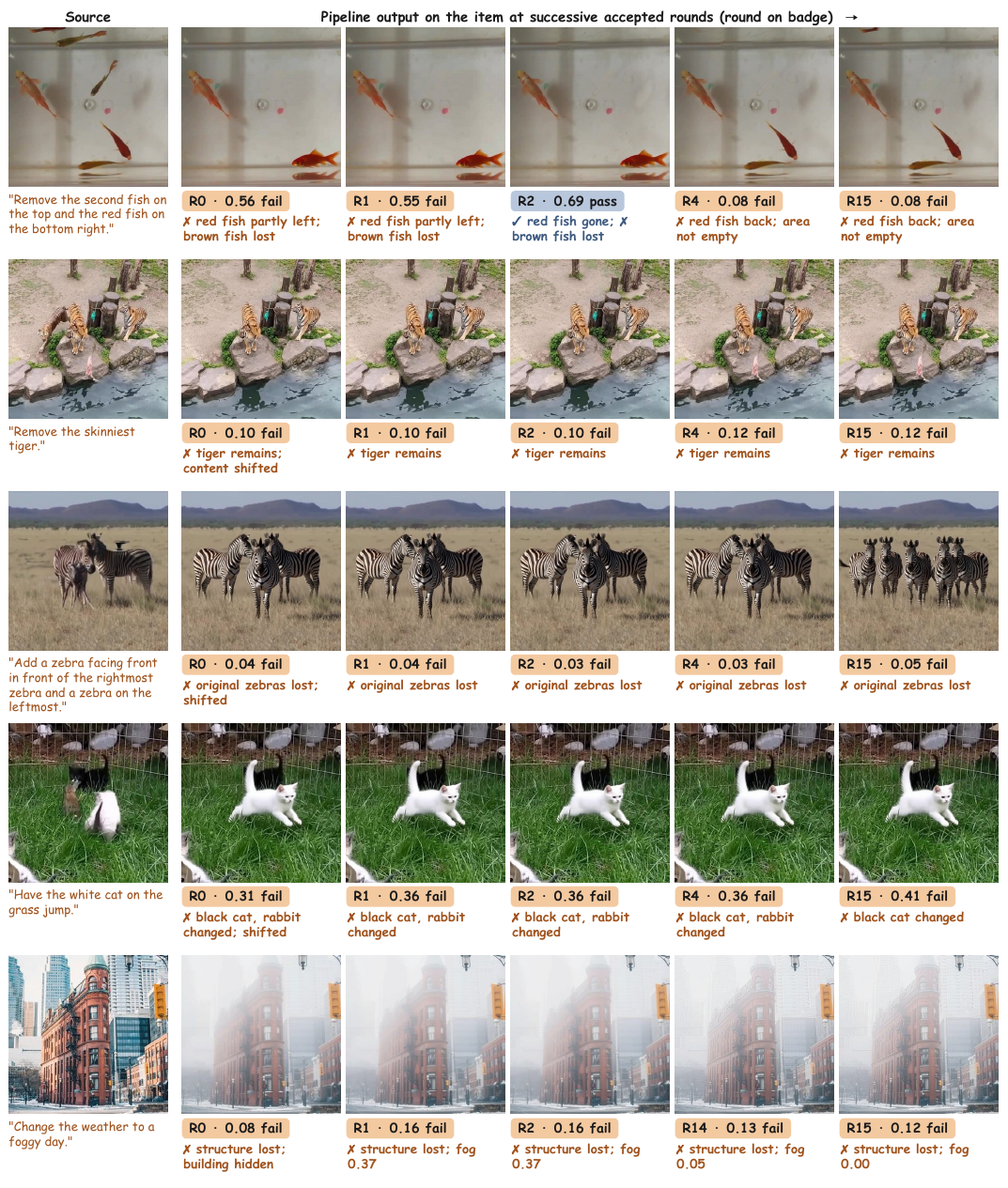}
\caption{Full RSI traces, failure cases.}
\label{fig:supp_traces_fail}
\end{figure*}

\begin{figure*}[t]
\centering
\includegraphics[width=0.85\linewidth]{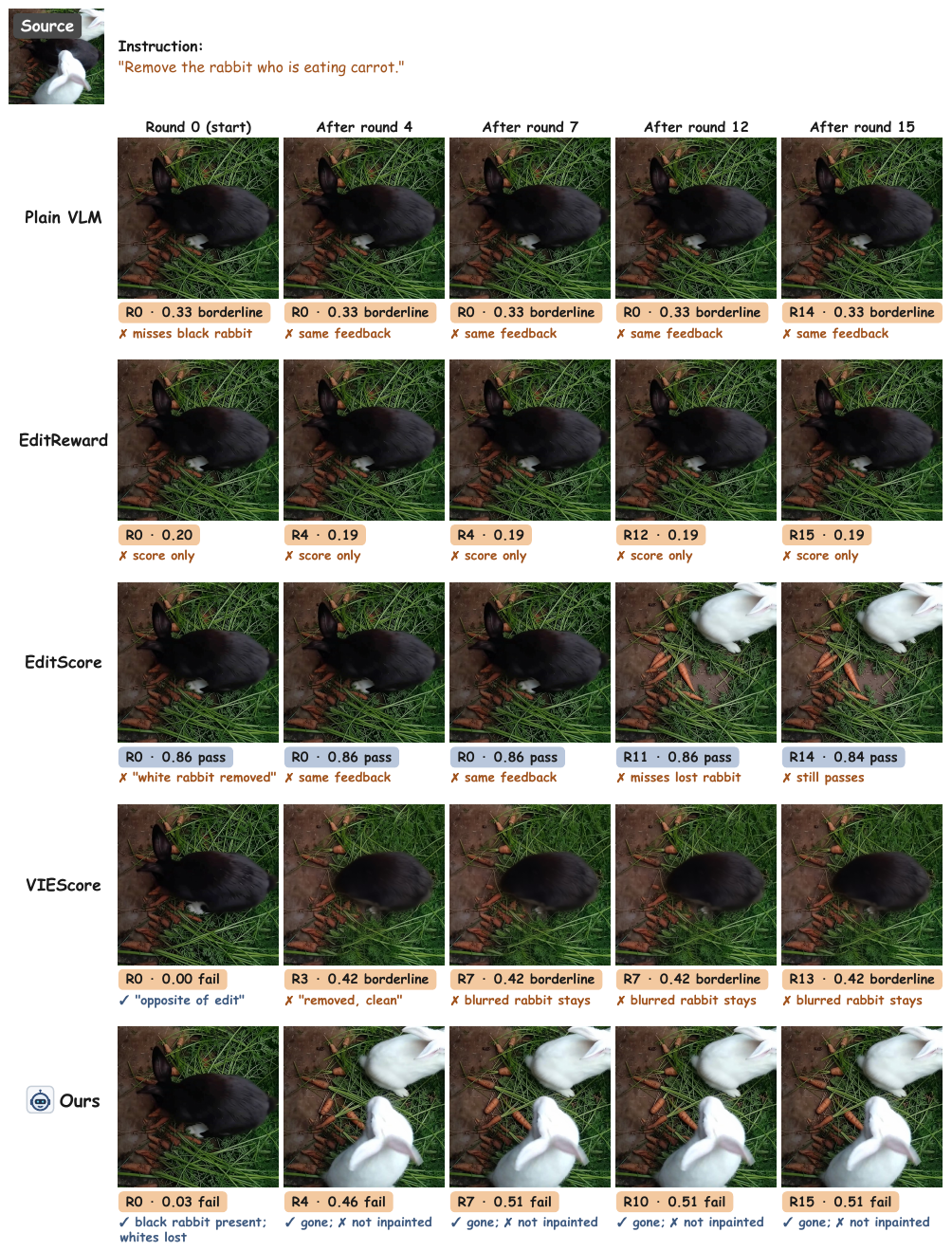}
\caption{RSI with different reward signals over rounds. Each column shows the latest accepted pipeline at or before the indicated round (the badge gives the pipeline's actual round). Pipelines optimized with the baseline rewards accept fewer changes. With our verifier, the round-15 output removes the black rabbit and keeps both white rabbits, but it is still rejected because the inpainted region scores low.}
\label{fig:supp_methods_rounds}
\end{figure*}

\begin{figure*}[t]
\centering
\includegraphics[width=0.92\linewidth]{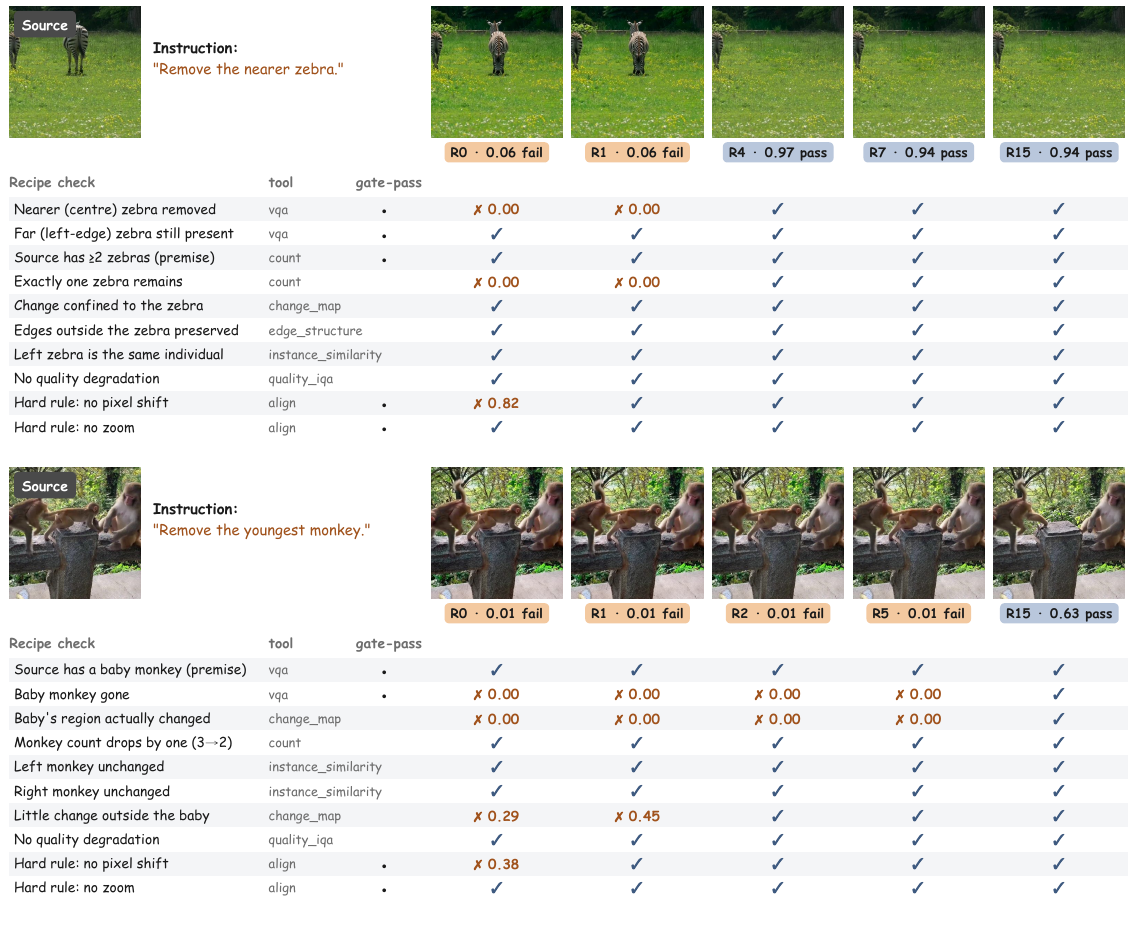}
\caption{Recipes and per-check outcomes over RSI rounds. Cells show $\checkmark$ when the check is met and $\times$ with the measured score otherwise. Because the recipe is fixed, changes in the cells reflect only changes in the pipeline's output.}
\label{fig:supp_recipe_trace}
\end{figure*}

\begin{figure*}[t]
\centering
\includegraphics[width=0.7\linewidth]{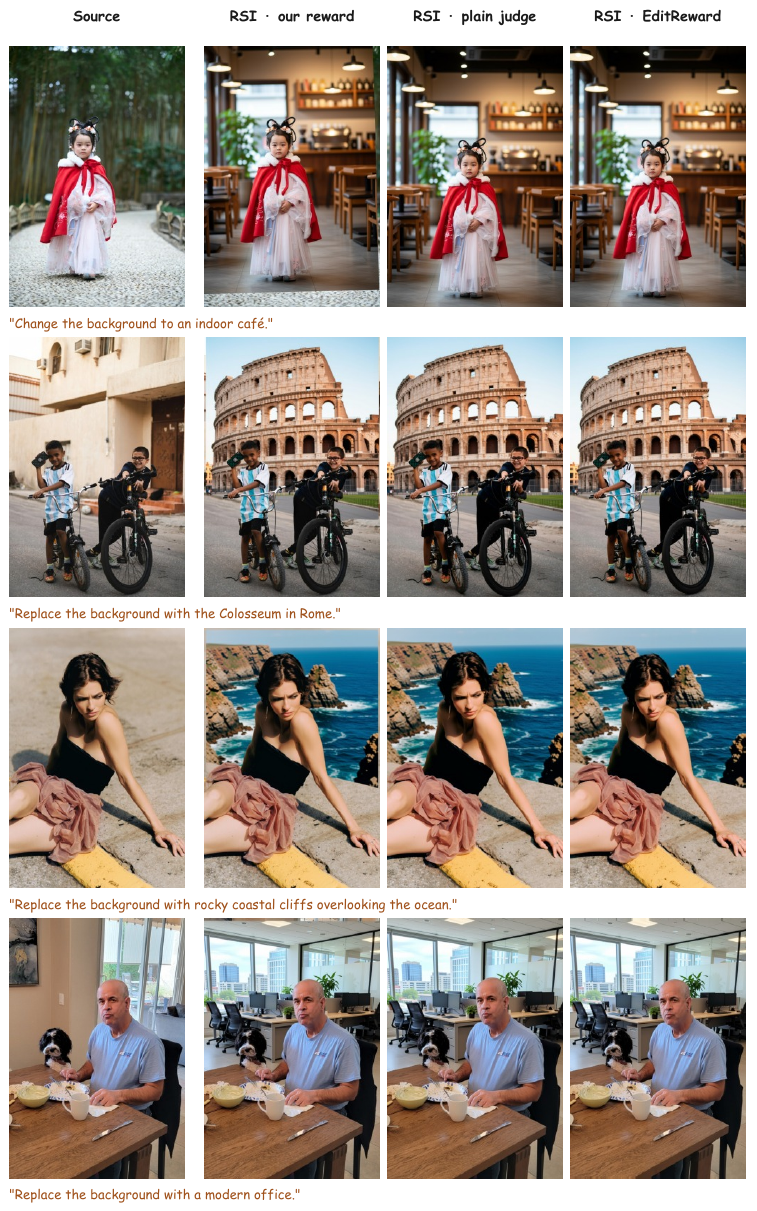}
\caption{Failure case of RSI with our verifier as reward: background replacement. The pipeline copies source pixels back into the output, including a strip along the border (café, office) and the ground (street, cliffs), which keeps the preservation and pixel-shift checks high. The pipelines optimized with the plain judge or EditReward regenerate these regions.}
\label{fig:supp_rsi_border}
\end{figure*}

Full traces over all accepted rounds are shown in \cref{fig:supp_traces_ok,fig:supp_traces_fail}, an example under each reward in \cref{fig:supp_methods_rounds}, and the per-check outcomes of two recipes in \cref{fig:supp_recipe_trace}. We also notice some failure cases for RSI against our verifier. The model tends to copy paste partially the edited background to maintain pixel alignment but keeps some margin pixels unchanged as shown in \cref{fig:supp_rsi_border}

\section{Runtime and Computational Cost}
\label{app:cost}
Recipe construction is performed once per source--instruction pair. Each additional candidate requires only execution of the fixed recipe, including any VLM-based measurements that it specifies. No further recipe-agent reasoning is required.
\begin{itemize}
\item \textbf{Construction}: on average 5.0 agent turns, 4.1 tool calls and 1.7 \texttt{test\_recipe} runs per pair (\cref{tab:cat_calls_groups}). In batch filtering, $\sim$260 GPUs process $\sim$9,600 pairs per hour, i.e.\ $\approx$1.6 GPU-minutes per pair including LLM serving and tool execution.
\item \textbf{Execution}: a recipe has 10.4 checks on average; executing it costs $\sim$2--3 GPU-seconds per candidate (measured in the RL reward server, $\sim$26 candidates per GPU-minute).
\item \textbf{Best-of-$K$}: total cost is approximately $C_{\mathrm{construct}}+K C_{\mathrm{execute}}$, giving a mean per-candidate cost of $C_{\mathrm{construct}}/K+C_{\mathrm{execute}}$.
\end{itemize}

The full 1.81M-pair filtering run took $\approx$45--50k GPU-hours on a mixed H200/H100/A100 fleet.
For reference, the same construction with a proprietary API backbone (Gemini) took 164\,s per episode on average (p50 156\,s, p90 240\,s) at about \$0.043 per pair.
Learned reward models and direct VLM judges need no construction, so they are cheaper per candidate. Our verifier amortizes its construction cost as $K$ grows (best-of-$K$, RL), where execution alone costs 2--3 GPU-s per candidate.

\section{Limitations and Failure Cases}
\label{app:limits}
\paragraph{Global changes and ambiguous preservation.}
Preservation is harder to define when an instruction changes the overall tone, style, or environment. Conservative checks may reject valid edits; for global tone edits, recall is $0.43$ despite high precision. Compound or underspecified instructions can also lead to requirements that are difficult to satisfy simultaneously.

\paragraph{Limits of individual measurements.}
OCR can detect incorrect or missing text without adequately capturing typography defects. Feature similarity and face-identity measurements may miss subtle appearance changes, while a missing detection can make a check inconclusive. These limitations remain even when several measurements are combined.

\paragraph{Limits of downstream improvement.}
A verifier can identify an unsuccessful edit without providing an editor capable of correcting it. The low movement scores in RSI illustrate this distinction. 
Representative failure modes observed in the human evaluation are:
(i) \emph{global tone and style edits}, where conservative preservation checks reject valid edits when the whole image legitimately changes colour (recall 0.43 on global tone);
(ii) \emph{text edits}, where OCR detects wrong or missing characters but not typography artifacts such as warped glyphs or a wrong font (precision 0.71);
(iii) \emph{portraits}, where identity thresholds calibrated on unchanged faces are permissive for subtle identity drift;
(iv) \emph{multi-edit instructions}, where contradictory or underspecified sub-edits can produce recipes that no edit can satisfy; and
(v) \emph{editor-limited categories} in RSI (movement, replacement), where the verifier rejects outputs the editor cannot improve.



\end{document}